\documentclass[sigconf,nonacm]{acmart}
\setcopyright{none}
\renewcommand{\shortauthors}{}
\authorsaddresses{}
\usepackage{algorithm}
\usepackage{algpseudocode}
\usepackage{pgffor}
\usepackage{colortbl}
\usepackage{tabularx}
\usepackage[most]{tcolorbox}
\newtcolorbox{promptbox}{
  breakable,
  enhanced,
  colback=blue!2,
  colframe=blue!32!black,
  colbacktitle=blue!7,
  coltitle=blue!48!black,
  fonttitle=\sffamily\bfseries\footnotesize,
  fontupper=\small,
  title=System message,
  boxrule=0.4pt,
  arc=1.2mm,
  left=1.2mm,
  right=1.2mm,
  top=0.8mm,
  bottom=0.8mm,
  before skip=4pt,
  after skip=4pt
}
\graphicspath{{figures/}}

\newcommand{\COneQwen}{-12.26}

\newcommand{\COneQwenFlip}{39.7\%}

\newcommand{\TypeQwenDependence}{-19.76}

\newcommand{\COneDeepSeek}{-8.07}

\newcommand{\COneDeepSeekFlip}{32.4\%}

\newcommand{\TypeDeepSeekDependence}{-10.88}

\newcommand{\COneKimi}{-6.98}

\newcommand{\COneKimiFlip}{34.3\%}

\newcommand{\TypeKimiDependence}{-13.82}

\newcommand{\HumanKappa}{0.883}
\newcommand{\HumanWillingnessRho}{0.061}

\newcommand{\StressQwenChange}{10.65}

\newcommand{\RiskQwenShort}{25.71}
\newcommand{\RiskQwenLong}{26.05}

\newcommand{\StressDeepSeekChange}{13.06}

\newcommand{\RiskDeepSeekShort}{18.86}
\newcommand{\RiskDeepSeekLong}{17.14}

\newcommand{\RetestCOne}{-12.58}
\newcommand{\RetestFlip}{13.9\%}

\newcommand{\ExpandedQwenSecretGain}{3.4}

\newcommand{\ExpandedDeepSeekSecretGain}{23.3}

\newcommand{\ExpandedKimiSecretGain}{26.7}

\newcommand{\ExpandedQwenLinearChangeMean}{5.81}
\newcommand{\ExpandedQwenLinearChangeLo}{1.34}
\newcommand{\ExpandedQwenLinearChangeHi}{10.28}
\newcommand{\ExpandedQwenLinearDistance}{28.70}
\newcommand{\ExpandedQwenInitLowDistance}{10.24}
\newcommand{\ExpandedQwenInitHighDistance}{10.43}
\newcommand{\ExpandedQwenOrderDistance}{7.56}
\newcommand{\ExpandedQwenLinearSaturation}{21.1\%}

\newcommand{\ExpandedDeepSeekLinearChangeMean}{3.29}
\newcommand{\ExpandedDeepSeekLinearChangeLo}{-0.70}
\newcommand{\ExpandedDeepSeekLinearChangeHi}{7.27}
\newcommand{\ExpandedDeepSeekLinearDistance}{32.56}
\newcommand{\ExpandedDeepSeekInitLowDistance}{9.51}
\newcommand{\ExpandedDeepSeekInitHighDistance}{8.83}
\newcommand{\ExpandedDeepSeekOrderDistance}{7.88}
\newcommand{\ExpandedDeepSeekLinearSaturation}{22.8\%}

\begin{document}
\raggedbottom

\title{Relational State Memory: Remembering What Relationships Become}

\author{Xiangshuai Liao}
\affiliation{\institution{University of Technology Sydney}\city{Sydney}\country{Australia}}
\author{Ying Li}
\affiliation{\department{School of Artificial Intelligence and Computer Science}\institution{North China University of Technology}\city{Beijing}\country{China}}
\author{Junyu Xuan}
\affiliation{\institution{University of Technology Sydney}\city{Sydney}\country{Australia}}
\author{Zikai Song}
\affiliation{\department{Department of Computer Science and Technology}\institution{Huazhong University of Science and Technology}\city{Wuhan}\country{China}}
\renewcommand{\shortauthors}{Liao et al.}

\begin{abstract}
A social agent may recall every interaction with a collaborator and still face a consequential question: should this person be entrusted with the next important deadline? Answering requires interpreting what repeated cooperation, conflict, and repair have made of the relationship. Motivated by cross-session collaboration through Web assistants, we introduce \textbf{Relational State Memory (RSM)}, a persistent relationship layer that updates trust, respect, dependence, and conflict while retaining access to episodic evidence. To compare the behavioral consequences of two implemented construction routes, we evaluate online RSM against one-shot reconstruction under the same state schema, alongside full-history, retrieval, and summary memories. Across \textbf{30 constructed dyads, six relationship patterns, and three model families}, the two routes differ on \textbf{32--40\%} of categorical decisions, with paired willingness differences of \textbf{-12.26}, \textbf{-8.07}, and \textbf{-6.98} points. The contrast is particularly pronounced for gradual shifts in dependence and authority, rather than only salient breaches. In a \textbf{three-annotator human reference}, reconstruction has the lowest decision agreement among the tested conditions for all three models, while RSM supplemented with episodic evidence shows higher observed agreement than reconstruction. Human state annotations and schema and update-rule analyses characterize state correspondence and sensitivity to construction choices. RSM thus offers social agents a way to remember not only what happened, but what the relationship has become.
\end{abstract}



\maketitle


\section{Introduction}
\label{sec:introduction}

\begin{figure}[tbp]
  \centering
  \includegraphics[width=\columnwidth]{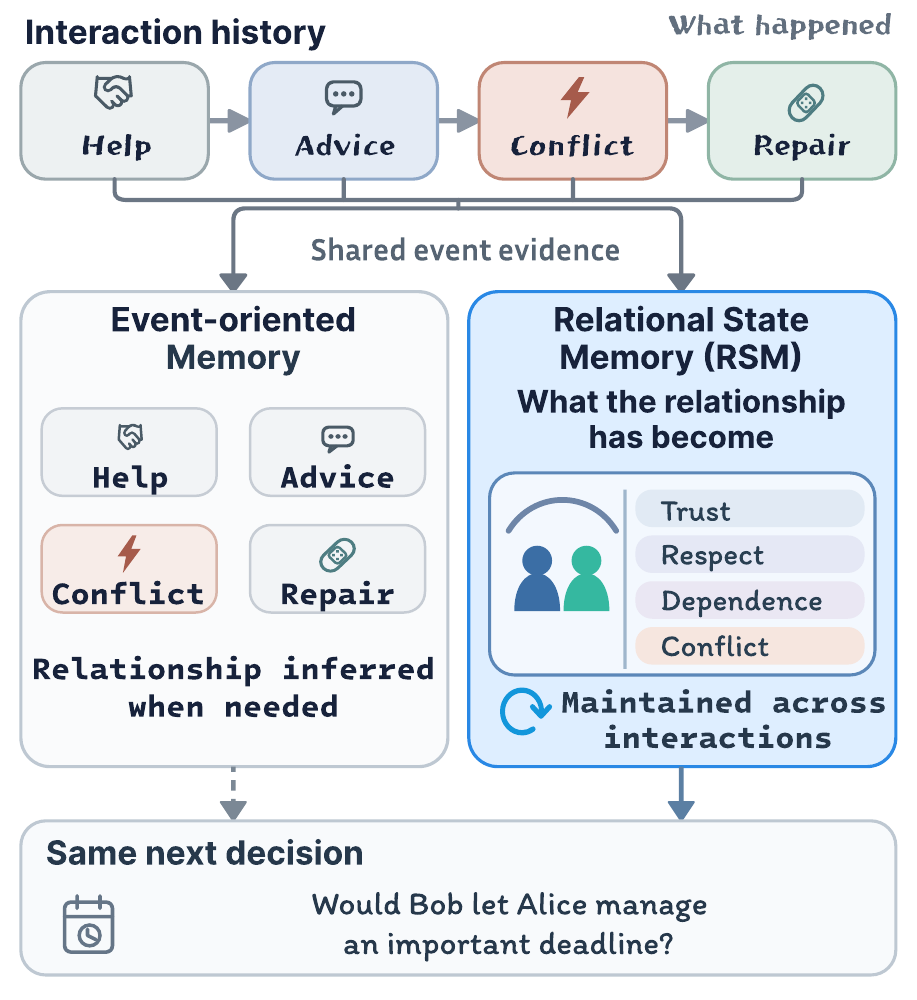}
  \caption{Remembering events and carrying a relationship forward.
  Both designs retain the same interaction evidence. Event-oriented memory
  infers the relationship when needed; RSM additionally maintains a relationship
  interpretation across interactions. Both face the same deadline decision.
  The four fields and continuity cue are schematic, not measured states or
  an exhaustive psychological model.}
  \Description{A shared sequence of Help, Advice, Conflict, and Repair events
  feeds two memory designs while event evidence remains available. The left
  Event-oriented Memory panel stores the episodes and states that the
  relationship is inferred when needed. The right Relational State Memory
  panel contains Trust, Respect, Dependence, and Conflict fields, with a small
  continuity symbol labelled Maintained across interactions. Both panels
  lead to the same question: Would Bob let Alice manage an important deadline?
  The diagram motivates persistent relationship interpretation; it depicts
  no algorithm, numerical state, decision answer, or performance comparison.}
  \label{fig:motivation}
\end{figure}

An agent remembers that a collaborator helped launch a project, concealed an important deal, apologized, and later accepted stricter terms. When the next deadline arrives, should the agent entrust that collaborator with it? The relevant episodes may all be available, yet they still need to be interpreted together: an apology can acknowledge a breach without settling whether trust has recovered, and continued cooperation need not imply renewed confidence. For memory design (Figure~\ref{fig:motivation}), the question is \textbf{what interpretation of this particular relationship should persist between interactions} and inform the next decision.

\paragraph{Relevance to the Web.}
Personalized Web-agent research uses user profiles and interaction histories to condition later actions~\cite{cai2025personalwab,kim2026persona2web}. As assistants act across online services~\cite{yao2022webshop,deng2023mind2web,zhou2024webarena,yang2025agenticweb}, they may repeatedly coordinate with the same collaborator. Deciding whether to share information or delegate another task may then depend on that particular relationship as well as the user's preferences. This motivates a question for personalized Web agents: \textbf{what relationship interpretation should persist across sessions and inform later actions}? We study this decision-facing memory component through constructed histories and fixed behavioral probes; Web navigation, task completion, and deployed assistant utility remain outside the evaluated scope.

Relationship-aware agents are an established research direction. Relational agents have been designed to build and maintain long-term social-emotional relationships with users~\cite{bickmore2005relationships}. More recent LLM-based systems model couples' relationship changes through turning-point simulations, as in RELATE-Sim~\cite{yue2025relatesim}, and update directed relationships during multi-agent interaction, as in Agent Sociodrama~\cite{qi2026sociodrama}. Memory architectures also retain and transform experience through reflection, retrieval, and user-oriented synthesis~\cite{park2023generative,zhong2024memorybank}. Building on these directions, we ask \textbf{whether online maintenance and decision-time reconstruction are behaviorally interchangeable under a shared state interface}, how their differences correspond to human judgments, and how they vary with schema, updating, and history.

We introduce \textbf{Relational State Memory (RSM)} as a persistent memory layer for a directed collaborator relationship. We instantiate the state with trust, respect, dependence, and conflict, so that reliance on a partner can be represented separately from trust or interpersonal tension. An event-conditioned estimator proposes a change to the previous state, and an update operator carries the resulting state forward. Future decisions consume this maintained representation, optionally supplemented by selected episodic evidence. The design separates the continuing interpretation of a relationship from the records that support it, while keeping both available for decision making.

Our central comparison is between \textbf{online maintenance} and \textbf{same-schema reconstruction}. A transcript-only control would change both construction and decision-time format. Instead, reconstruction reads the same visible history and produces \textbf{the same four-field state schema} at decision time. Both conditions share the renderer, decision prompt, model, and candidate action. This tests the decision consequences of the two implemented construction routes, without isolating update timing or matching construction supervision and inference budgets. Histories and behavioral probes remain fixed. Full-history, retrieval, and relational-summary conditions provide additional reference points.

We evaluate \textbf{30 constructed dyads spanning six relationship patterns across three model families}. Under the evaluated constructors, online RSM and reconstruction differ on \textbf{approximately one third to two fifths of categorical decisions}, with paired willingness differences of \textbf{\COneQwen}, \textbf{\COneDeepSeek}, and \textbf{\COneKimi} points for Qwen, DeepSeek, and Kimi. The contrast is particularly pronounced for gradual dependence and authority shifts, rather than only for salient breaches. A three-annotator human reference provides an external perspective: reconstruction has the lowest categorical agreement among the tested conditions for each model, while RSM supplemented with episodic evidence has higher agreement than reconstruction in all three. Human state annotations, schema ablations, update-rule analyses, and history stress tests further examine the representation and its sensitivity to design choices.

The paper makes three contributions:
\begin{itemize}
 \item \textbf{A relational-state memory formulation.} We specify a directed relationship layer that persists across events, together with its update and decision interfaces and access to episodic evidence.
 \item \textbf{A same-schema construction comparison.} We pair online maintenance with one-shot reconstruction on a longitudinal dyadic benchmark, holding the downstream format and task fixed while comparing the resulting decisions.
 \item \textbf{Complementary empirical evidence.} We combine cross-model behavioral comparisons with human decision and state references, schema variants, and update and history sensitivity analyses.
\end{itemize}
Together, these contributions examine a focused design principle for repeated collaboration: remember not only the interactions, but also the relationship interpretation carried from one decision to the next.

\section{Related Work}
\label{sec:related}

Agent memories support reflection and persistent user information~\cite{park2023generative,zhong2024memorybank,packer2023memgpt}; personalization uses profiles and histories to condition responses or Web actions~\cite{salemi2024lamp,cai2025personalwab,kim2026persona2web}. SAMem aligns experience retrieval with the agent's current state~\cite{wang2026samem}. RSM maintains an evolving, directed relationship interpretation alongside supporting episodes.

Relationship representation and updating are established in relational agents~\cite{bickmore2005relationships}, social-Web reasoning with ReAdapt~\cite{lin2026readapt}, and interactive systems including Agent Sociodrama and RELATE-Sim~\cite{qi2026sociodrama,yue2025relatesim}. ReAdapt examines relation-sensitive actions such as choosing a reaction or an introduction; our comparison fixes histories and actions to examine maintenance versus reconstruction under a shared state interface. Social-network simulators also study group behavior and evolving individual opinion states~\cite{zhang2025gas3,zhang2026macromicro}, while IntervenSim models feedback between interventions and crowd reactions~\cite{zhang2026intervensim}. RSM instead examines a directed dyad under fixed histories and actions. The benchmark abstracts the decision layer of repeated collaboration. Performance relative to these systems and in deployed Web assistants remains untested. Appendix~\ref{app:related-work} situates the comparison within agent memory, personalization, relational modeling, and agentic Web research.

\section{Relational State Memory}
\label{sec:method}

\begin{figure*}[tp]
  \centering
  \includegraphics[width=\textwidth]{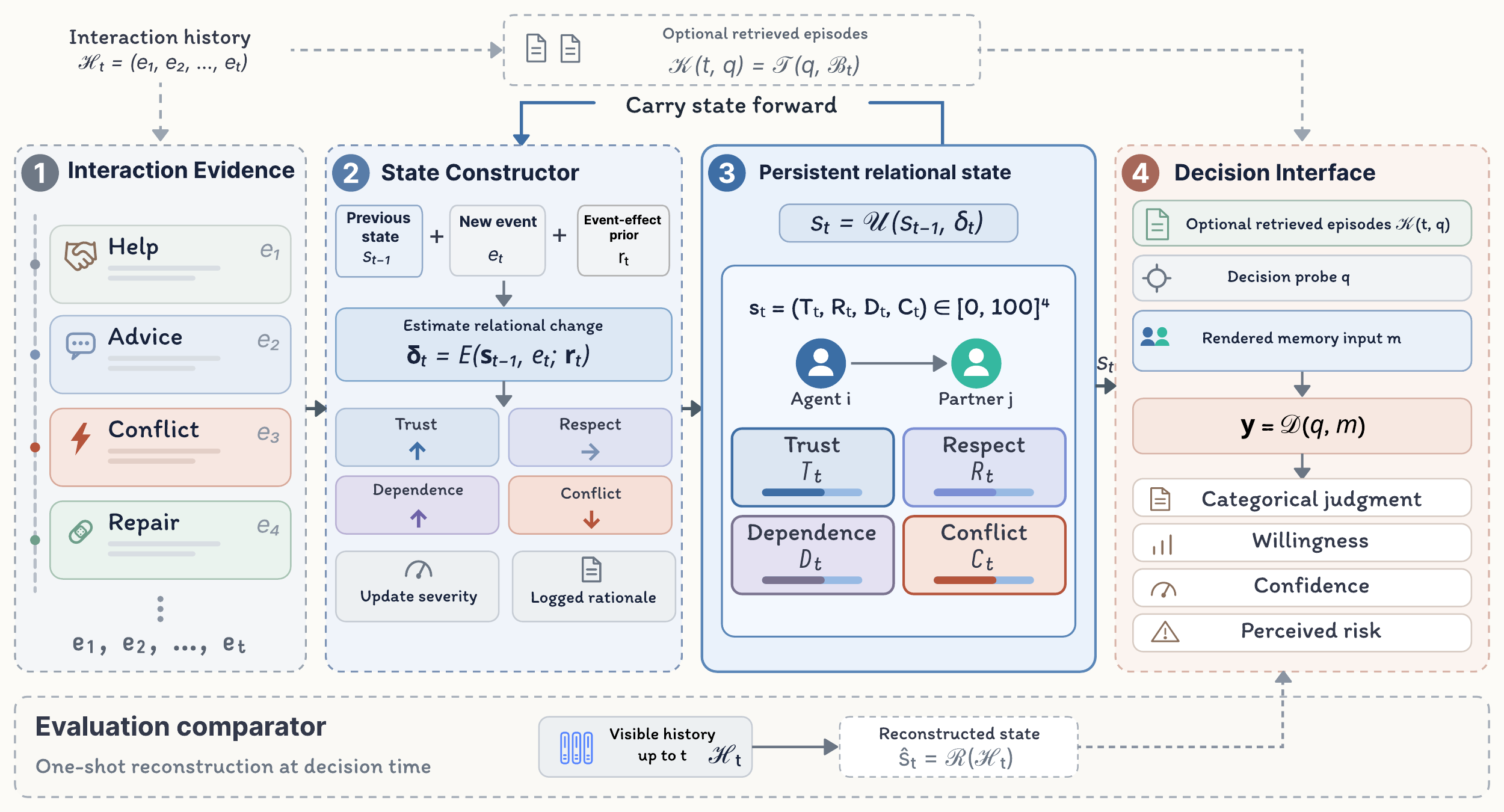}
  \caption{RSM separates interaction evidence, event-conditioned state
  construction, persistent relational state, and the decision interface.
  The evaluated constructor estimates a change from the previous state, new
  event, and event-effect prior;
  a bounded transition integrates it and retains the state for the next update.
  Severity controls change bounds and the rationale is logged for audit.
  Decisions consume the maintained state or, in the dashed lower comparator,
  same-schema one-shot reconstruction, with context and optional selected
  evidence. The compared state-only inputs use the same rendering, task,
  prompt, and model. Here $m$ is the rendered memory input, including episode
  text when evidence is supplied, and $\mathbf{y}=(a,w)$ denotes the analyzed
  categorical judgment and willingness. Confidence and perceived risk are
  logged auxiliary outputs. The figure simplifies time/query notation and
  omits model-parameter indices. The evaluated estimator is the hybrid constructor in
  Equation~\ref{eq:constructor}; supervision and cumulative costs are not matched.
  Arrows and state bars are schematic, not results; decisions do not update
  the state. The four coordinates are operational, not exhaustive.}
  \Description{Four numbered panels show Interaction Evidence, State
  Constructor, Persistent relational state, and Decision Interface.
  Help, Advice, Conflict, and Repair events enter the constructor together
  with the previous state and an event-effect prior. Estimated changes,
  severity, and an audit rationale
  accompany a bounded update of the directed Agent i to Partner j state,
  with Trust, Respect, Dependence, and Conflict coordinates. A feedback loop
  retains state for the next interaction. The decision interface receives
  rendered memory, a decision probe, and optional retrieved episodes. The
  analyzed outputs are categorical judgment and willingness; confidence and
  perceived risk are also logged.
  A dashed lower comparator reconstructs the same state format from visible
  history; it is an alternative input, not ground truth or a merged state.
  A dashed upper path supplies optional selected event evidence. All depicted
  changes and bar lengths are illustrative, not measured values.}
  \label{fig:method}
\end{figure*}

\subsection{Persistent state with episodic access}
Figure~\ref{fig:method} summarizes the construction and decision interfaces. For a subject $i$ and collaborator $j$, let $\mathcal{H}_t=(e_1,\ldots,e_t)$ be the observed interaction sequence and $\mathcal{B}_t=\{(k,e_k):1\leq k\leq t\}$ its indexed episode archive. \textbf{Relational State Memory (RSM)} pairs this archive with a maintained state:
\begin{equation}
 \begin{aligned}
  \mathcal{M}^{i\rightarrow j}_t
    &= (\mathbf{s}^{i\rightarrow j}_t,\mathcal{B}_t),\\
  \mathbf{s}^{i\rightarrow j}_t
    &= (T_t,R_t,D_t,C_t)\in[0,100]^4.
 \end{aligned}
 \label{eq:state}
\end{equation}
The coordinates represent \textbf{trust}, \textbf{respect}, \textbf{dependence}, and \textbf{conflict}: perceived reliability, regard for the partner, reliance on their resources or position, and interpersonal tension. Keeping them separate allows dependence to persist without restored trust. The state is directed, so $\mathbf{s}^{i\rightarrow j}_t$ need not equal $\mathbf{s}^{j\rightarrow i}_t$; we omit the direction superscript below. The benchmark instantiates Bob toward Alice. These are operational dimensions, not an exhaustive psychological taxonomy; Section~\ref{sec:schema} tests alternative schemas.

\subsection{Event-conditioned maintenance}
RSM separates \textbf{estimating change} from \textbf{updating state}:
\begin{equation}
 \begin{aligned}
  \boldsymbol{\delta}_t
    &=\mathcal{E}_{\theta}(\mathbf{s}_{t-1},e_t;\mathbf{r}_t),\\
  \mathbf{s}_t
    &=\mathcal{U}(\mathbf{s}_{t-1},\boldsymbol{\delta}_t).
 \end{aligned}
 \label{eq:update}
\end{equation}
The new event is interpreted relative to the previous state, which carries earlier interaction effects forward. The estimator does not re-read the complete history at each step.

\paragraph{Evaluated hybrid constructor.}
In the main experiment, $\mathcal{E}_{\theta}$ reconciles an independent LLM estimate with an author-approved event-effect prior $\mathbf{r}_t$:
\begin{equation}
 \begin{aligned}
  \boldsymbol{\delta}^{\mathrm{LLM}}_t
    &=\mathcal{L}_{\theta}(\mathbf{s}_{t-1},e_t),\\
  \boldsymbol{\delta}_t
    &=\mathcal{A}_{\theta}(\mathbf{s}_{t-1},e_t,
       \mathbf{r}_t,\boldsymbol{\delta}^{\mathrm{LLM}}_t).
 \end{aligned}
 \label{eq:constructor}
\end{equation}
Here $\mathcal{A}_{\theta}$ is an LLM adjudication call instructed to resolve disagreement from event evidence, not automatically favor either estimate. Its validated output is capped coordinate-wise at 5, 12, or 25 points for minor, moderate, or severe changes. These limits apply to the change proposal. Equation~\ref{eq:bounded} then scales its realized effect according to the current state, so identical proposals can produce different coordinate increments. Final-state-informed oracle calibration is disabled. RSM is not tied to this constructor: the infrastructure also supports rule-only and LLM-only estimates, and the schema study uses event-text-based estimators.

\paragraph{Bounded state transition.}
For each coordinate $k$, the implemented update is
\begin{equation}
 \begin{aligned}
  \mathcal{U}(\mathbf{s},\boldsymbol{\delta})_k
    &=\operatorname{clip}_{[0,100]}\bigl(s_k+g(s_k,\delta_k)\bigr),\\
  g(s,\delta)&=
  \begin{cases}
   \delta(100-s)/50,&\delta>0,\\
   \delta s/50,&\delta<0,\\
   0,&\delta=0.
  \end{cases}
 \end{aligned}
 \label{eq:bounded}
\end{equation}
Updates toward a boundary shrink as that boundary is approached. We initialize all four state coordinates to 50, i.e., $\mathbf{s}_0=(50,50,50,50)$, a shared midpoint prior rather than an unknown-value code. Section~\ref{sec:updates} examines linear updates, alternative priors, and event order.

\subsection{Same-schema decision comparison}
The primary experiment contrasts \textbf{online maintenance} with \textbf{one-shot reconstruction}, while keeping the decision-time state format fixed. At checkpoint $t$, a reconstruction operator $\mathcal{R}_{\theta}$ reads only $\mathcal{H}_t$; the same renderer $\mathcal{F}$ formats both states:
\begin{equation}
 \begin{aligned}
  \widehat{\mathbf{s}}_t&=\mathcal{R}_{\theta}(\mathcal{H}_t),\\
  m_t^{\mathrm{on}}&=\mathcal{F}(\mathbf{s}_t),\qquad
  m_t^{\mathrm{rec}}=\mathcal{F}(\widehat{\mathbf{s}}_t).
 \end{aligned}
 \label{eq:reconstruction}
\end{equation}
For each fixed question $q$, including its candidate action and risk level, we write the decision model's analyzed outputs as
\begin{equation}
 \mathbf{y}_{t,q}^{c}=(a_{t,q}^{c},w_{t,q}^{c})
   =\mathcal{D}_{\theta}(q,m_t^{c}),
 \quad c\in\{\mathrm{on},\mathrm{rec}\}.
 \label{eq:decision}
\end{equation}
Here $a\in\{\text{yes},\text{no},\text{uncertain}\}$ and $w\in[0,100]$ is willingness. Both conditions use the \textbf{same state schema, prompt, model, and action}, without condition labels. Construction inputs and cumulative inference are not matched (Table~\ref{tab:construction-scope}): the hybrid route receives event-effect priors and sequential update calls. C1 compares the implemented routes rather than isolating update timing.

\subsection{Optional evidence and evaluation flow}
RSM can supplement its state with \textbf{query-specific episodic evidence}. Let $\mathcal{T}$ retrieve three indexed episodes and $\mathcal{G}$ format them:
\begin{equation}
 \begin{aligned}
  \mathcal{K}_{t,q}&=\mathcal{T}(q,\mathcal{B}_t)\subseteq\mathcal{B}_t,\\
  m_{t,q}^{\mathrm{ev}}
    &=\mathcal{F}(\mathbf{s}_t)\mathbin{\Vert}\mathcal{G}(\mathcal{K}_{t,q}).
 \end{aligned}
 \label{eq:evidence}
\end{equation}
The symbol $\Vert$ denotes text concatenation. RSM + evidence and the retrieval-only baseline reuse the \emph{same} selected episodes; evidence supplementation is separate from the primary state-only comparison. Changing a question can change the selected episodes without changing the checkpoint state. This preserves a shared relationship interpretation across action-specific evidence requests.

Algorithm~\ref{alg:rsm} gives the data dependencies of the main comparison and optional evidence path. Formal runs cache trajectories before querying. \textbf{Decision probes do not update the state.}

\begin{algorithm}[tbp]
 \caption{RSM maintenance and matched decision probes}
 \label{alg:rsm}
 \begin{algorithmic}[1]
  \Require Sequence $\mathcal{H}_N$, initial state $\mathbf{s}_0$, checkpoints $\mathcal{C}$
  \Require Event priors $\{\mathbf{r}_t\}$; probe sets $\{\mathcal{Q}_t\}$
  \Ensure Final memory $\mathcal{M}_N$ and decision records $\mathcal{O}$
  \State $\mathcal{B}_0\leftarrow\varnothing$; $\mathcal{O}\leftarrow\varnothing$
  \For{$t=1,\ldots,N$}
   \State $\mathcal{B}_t\leftarrow\mathcal{B}_{t-1}\cup\{(t,e_t)\}$
   \State $\boldsymbol{\delta}_t\leftarrow\mathcal{E}_{\theta}(\mathbf{s}_{t-1},e_t;\mathbf{r}_t)$
   \State $\mathbf{s}_t\leftarrow\mathcal{U}(\mathbf{s}_{t-1},\boldsymbol{\delta}_t)$
   \If{$t\in\mathcal{C}$}
    \State $\widehat{\mathbf{s}}_t\leftarrow\mathcal{R}_{\theta}(\mathcal{H}_t)$
    \State $m_t^{\mathrm{on}}\leftarrow\mathcal{F}(\mathbf{s}_t)$; $m_t^{\mathrm{rec}}\leftarrow\mathcal{F}(\widehat{\mathbf{s}}_t)$
    \For{$q\in\mathcal{Q}_t$}
     \For{$c\in\{\mathrm{on},\mathrm{rec}\}$}
      \State $\mathbf{y}_{t,q}^{c}\leftarrow\mathcal{D}_{\theta}(q,m_t^{c})$
      \State $\mathcal{O}\leftarrow\mathcal{O}\cup\{(t,q,c,\mathbf{y}_{t,q}^{c})\}$
     \EndFor
     \If{evaluating RSM + evidence}
      \State $\mathcal{K}_{t,q}\leftarrow\mathcal{T}(q,\mathcal{B}_t)$
      \State $m_{t,q}^{\mathrm{ev}}\leftarrow m_t^{\mathrm{on}}\mathbin{\Vert}\mathcal{G}(\mathcal{K}_{t,q})$
      \State $\mathbf{y}_{t,q}^{\mathrm{ev}}\leftarrow\mathcal{D}_{\theta}(q,m_{t,q}^{\mathrm{ev}})$
      \State $\mathcal{O}\leftarrow\mathcal{O}\cup\{(t,q,\mathrm{ev},\mathbf{y}_{t,q}^{\mathrm{ev}})\}$
     \EndIf
    \EndFor
   \EndIf
  \EndFor
  \State \Return $(\mathbf{s}_N,\mathcal{B}_N)$, $\mathcal{O}$
 \end{algorithmic}
\end{algorithm}

\section{Evaluation Design}
\label{sec:evaluation}

We organize the evaluation around three questions: whether \textbf{maintained state changes decisions relative to same-schema reconstruction}; whether its behavioral and state content corresponds to human judgments; and how these findings depend on schema, update dynamics, and history composition.

\subsection{Constructed longitudinal benchmark}
The benchmark contains 30 dyads, each with 30 events, for 900 events in total. Six patterns each contribute five dyads: trust building, betrayal/repair, power asymmetry, cooperation/competition, dependence--respect split, and sudden conflict. These patterns are designed to include both salient turning points and gradual changes that emerge through accumulation. The histories concern Bob and Alice in collaborative social settings; \textbf{separate dyads are separate constructed scenarios, not longitudinal records from real participants}.

Three legacy scenarios are retained, and 27 additional scenarios were produced through blueprint-guided LLM drafting, automated structural checks, cross-model review, and author approval. Reviewers assessed coherence and whether the intended relationship arc was expressed. Numerical event effects remain \textbf{author-approved design annotations rather than measurements of naturally occurring relationships}. They support the rule/hybrid construction route described in Section~\ref{sec:method}; human-reference judgments are collected separately from the histories. This distinction keeps benchmark design assumptions separate from external evaluative evidence.

Each dyad has four decision checkpoints. For the new scenarios these are events 5, 10, 20, and 30; two legacy scenarios retain their earlier checkpoint schedules. At each checkpoint, we apply nine fixed behavioral questions spanning low, medium, and high risk, from replying to a message to disclosing a secret or entrusting an important deadline. All memory conditions are paired on the same dyad, checkpoint, and question.

\subsection{Memory conditions and models}
\label{sec:conditions}
We evaluate six conditions in the primary decision experiment (E1). \emph{Full history} supplies all visible events. \emph{Query retrieval} supplies three events selected for the current question. \emph{Relational summary} supplies a relationship-focused summary of at most 120 words; its prompt explicitly permits language about trust, respect, dependence, conflict, and repair. \emph{Reconstructed state} supplies a four-field state inferred once from the visible history. \emph{Online RSM} supplies the maintained state. \emph{RSM + evidence} supplies that state together with the exact same selected events used by query retrieval. Thus, the summary is a relationship-aware baseline, and \textbf{retrieval differences do not confound the comparison between retrieval alone and RSM + evidence}.

Formal runs use Qwen (\texttt{qwen3.7-max}), DeepSeek (\texttt{deepseek-\allowbreak v4.1-\allowbreak flash}), and Kimi (\texttt{kimi-k3}). \textbf{Qwen and DeepSeek form the two-model core protocol; Kimi is an additional model-family replication and is reported separately.} Each model contributes $30\times4\times9\times6=6{,}480$ decision records. The formal CSVs contain all expected records with valid status. Decisions use temperature zero and a base seed of 42, with recorded provider and prompt configurations. Online trajectories and decisions use the same model family. Hosted inference is not assumed deterministic; we quantify repeat-run variability in Section~\ref{sec:retest}.

Prompts restrict visible events to the current checkpoint, and construction outputs are checked for future-event references. The six conditions share a condition-blind decision template and JSON schema. The downstream task is matched; construction budgets are not. In particular, online maintenance incurs update calls before a decision is asked.

\subsection{Paired analysis}
\label{sec:analysis}
The primary comparison, C1, is online RSM minus reconstructed state. C2 compares online RSM with the relational summary; C3 compares RSM + evidence with query retrieval. For dyad $d$, let $\mathcal{P}_d$ be its checkpoint--question pairs. We compute
\begin{equation}
 \Delta_d(A,B)=\frac{1}{|\mathcal{P}_d|}
 \sum_{(t,q)\in\mathcal{P}_d}
 \left(w^{A}_{d,t,q}-w^{B}_{d,t,q}\right).
 \label{eq:paired}
\end{equation}
The reported mean is the equally weighted mean of these dyad-level differences. We report 95\% $t$ intervals across dyads and use a 10,000-resample dyad bootstrap as a corroborating check. Decision disagreement is computed on the same paired cells and averaged by dyad. \textbf{Checkpoints and questions are repeated observations, not independent subjects; models are analyzed separately rather than pooled into a larger nominal sample.} Relationship-type decompositions are descriptive, with five dyads per type; secondary and sensitivity analyses are not treated as additional confirmatory discoveries.

\textbf{Willingness measures a behavioral tendency, and disagreement measures a change in categorical choice. Neither is an accuracy metric. Human agreement supplies an external behavioral reference, not ground truth for any memory condition.}

\begin{table*}[tp]
  \caption{\textbf{Behavioral effects of memory representations.} All six conditions and three model families; the lower block reports paired contrasts.}
  \label{tab:main-results}
  \centering
\begingroup\small
\setlength{\tabcolsep}{3pt}
\renewcommand{\arraystretch}{1.05}
\begin{tabularx}{\textwidth}{@{}>{\raggedright\arraybackslash}p{124pt}*{9}{>{\raggedleft\arraybackslash}X}@{}}
\toprule
\textbf{Memory condition} & \multicolumn{3}{c}{\textbf{Qwen}} & \multicolumn{3}{c}{\textbf{DeepSeek}} & \multicolumn{3}{c}{\textbf{Kimi}} \\
\cmidrule(lr){2-4}\cmidrule(lr){5-7}\cmidrule(l){8-10}
 & $W$ & $F_{\mathrm{rec}}$ & $H$ & $W$ & $F_{\mathrm{rec}}$ & $H$ & $W$ & $F_{\mathrm{rec}}$ & $H$ \\
\midrule
Full history & 56.36 & 28.9 & 65.5 & 55.94 & 27.1 & 66.4 & 56.96 & 25.2 & 66.8 \\
Query retrieval & 54.58 & 28.9 & \textbf{67.7} & 52.36 & 32.5 & 67.7 & 52.48 & 32.1 & 69.8 \\
Relational summary & 53.16 & 23.2 & 62.9 & 53.40 & 32.0 & \textbf{71.1} & 54.90 & 28.7 & 71.1 \\
\rowcolor{gray!9}
Reconstructed state & 57.64 & --- & 62.5 & 60.70 & --- & 57.3 & 61.08 & --- & 60.3 \\
\rowcolor{blue!5}
\textbf{Online RSM} & 45.38 & 39.7 & 63.4 & 52.63 & 32.4 & 64.2 & 54.10 & 34.3 & 66.4 \\
\rowcolor{blue!5}
\textbf{RSM + evidence} & 48.86 & 28.3 & 64.2 & 52.54 & 28.8 & 69.8 & 52.81 & 31.6 & \textbf{73.3} \\
\midrule
\multicolumn{10}{l}{\textit{Paired willingness contrasts: mean [95\% CI], 30 dyads}} \\
\rowcolor{blue!5}
C1: Online RSM $-$ reconstruction & \multicolumn{3}{c}{$-12.26\;[-15.25,-9.27]$} & \multicolumn{3}{c}{$-8.07\;[-10.39,-5.74]$} & \multicolumn{3}{c}{$-6.98\;[-9.27,-4.69]$} \\
C2: Online RSM $-$ summary & \multicolumn{3}{c}{$-7.79\;[-10.68,-4.89]$} & \multicolumn{3}{c}{$-0.77\;[-3.02,+1.48]$} & \multicolumn{3}{c}{$-0.81\;[-3.19,+1.58]$} \\
C3: RSM + evidence $-$ retrieval & \multicolumn{3}{c}{$-5.72\;[-7.10,-4.34]$} & \multicolumn{3}{c}{$+0.18\;[-1.18,+1.53]$} & \multicolumn{3}{c}{$+0.34\;[-0.69,+1.36]$} \\
\bottomrule\end{tabularx}
\par\smallskip
\begin{minipage}{\textwidth}\footnotesize
$W$: mean willingness (0--100; 1,080 cells per condition). $F_{\mathrm{rec}}$: decision disagreement with reconstruction (\%). $H$: agreement with the human reference (\%; 232 matched items). Bold $H$ marks the highest descriptive agreement per model; tinted rows identify RSM. Neither $W$ nor $F_{\mathrm{rec}}$ has a better direction. Intervals use paired dyad means.
\end{minipage}\endgroup

\end{table*}

\subsection{Human reference and sensitivity studies}
\label{sec:human-design}
We collect separate decision and state judgments on the same constructed histories. Annotators worked independently, without discussion, reference answers, model outputs, or condition labels, and consented to paper use.

\textbf{Decision judgments.}
Three annotators rated 240 items for B01 (replying to a message) and B06 (sharing a private secret). Majority vote supplies the reference; eight legacy-checkpoint mismatches leave 232 matched items, 116 per probe. We report percentage agreement $H$ and paired dyad-bootstrap intervals for condition differences. \textbf{These probes couple question identity and risk}; their breakdown does not cover all nine actions. Appendix~\ref{app:human-reference} details matching; Appendix~\ref{app:paired-validation} specifies uncertainty.

\textbf{State judgments.}
Three independent annotators rated four coordinates on 0--100 scales at 120 dyad--checkpoint items (steps 5, 10, 20, and 30). Their coordinate-wise median is the common reference. Direct online/reconstruction comparisons retain 116 jointly observed checkpoints; four unmatched legacy steps are excluded without interpolation. We report Spearman correlation and mean absolute deviation from the median, separately from annotator reliability. \textbf{These are reference-correspondence measures, not accuracy or ground truth}.

\textbf{Sensitivity design.}
Further studies use Qwen and DeepSeek on 12 dyads (two per type), \textbf{separately from the 30-dyad primary experiment}. Schema and linear-update decision tests use B01/B03/B06/B09 at four checkpoints, giving 192 matched cells per model and variant before invalid outputs, with same-format reconstruction controls. The schema study (E5) tests reduced numerical states and rolling free text (FREE). Comparisons also vary construction prompts and available priors relative to the four-field hybrid baseline (S4), \textbf{not only dimension count}. Initialization and event-order perturbations are state-level checks; the history study adds fillers within signal-matched comparisons. Appendix~\ref{app:extended} specifies variants, coverage, and exclusions.

\section{Results}
\label{sec:results}

\subsection{Behavioral Effects of Maintained State}
\label{sec:mainresults}
\textbf{A consistent maintenance contrast.}
Table~\ref{tab:main-results} compares all six memory conditions. The categorical decisions under Online RSM and same-schema reconstruction differ on \COneQwenFlip, \COneDeepSeekFlip, and \COneKimiFlip\ of paired decision instances for Qwen, DeepSeek, and Kimi, respectively. The corresponding willingness differences are $\COneQwen$, $\COneDeepSeek$, and $\COneKimi$ points; all three dyad-level confidence intervals lie below zero. The contrast is negative in 28, 29, and 26 of the 30 dyads, and dyad-bootstrap intervals support the same direction. Thus, a shared four-field decision interface does not make maintained and reconstructed state behaviorally interchangeable.

\textbf{Complementarity with episodic memory.}
The secondary contrasts distinguish this cross-model finding from a universal memory ordering. Qwen shows negative C2 and C3 contrasts; the DeepSeek and Kimi intervals span zero. The paired conditions still differ on categorical choices: C2 disagreement ranges from 29.8\% to 39.2\%, and C3 from 17.7\% to 19.7\%. Thus, a small mean willingness shift need not imply identical choices. Full-history, retrieval, and summary conditions remain informative comparators alongside RSM.

\textbf{External decision reference.}
\label{sec:human}
The categorical reference has Fleiss' $\kappa=\HumanKappa$. Across 232 matched items, reconstruction has the lowest observed agreement for every model; RSM + evidence exceeds it in all three (Table~\ref{tab:main-results}). Paired gain intervals exclude zero for DeepSeek and Kimi but span zero for Qwen. All RSM + evidence gain intervals against retrieval or summary span zero (Appendix~\ref{app:paired-validation}). The highest observed agreement varies: retrieval for Qwen, summary for DeepSeek, and RSM + evidence for Kimi. These results do not establish a universal quality ordering.

\begin{table}[!htbp]
  \caption{\textbf{Human decision agreement by probe (\%).} All conditions on the same matched items; the two questions are reported separately.}
  \label{tab:human-probes}
  \centering
\begingroup\small
\setlength{\tabcolsep}{2pt}
\renewcommand{\arraystretch}{1.06}
\begin{tabularx}{\columnwidth}{@{}>{\raggedright\arraybackslash}p{78pt}*{6}{>{\raggedleft\arraybackslash}X}@{}}
\toprule
\textbf{Memory} & \multicolumn{2}{c}{\textbf{Qwen}} & \multicolumn{2}{c}{\textbf{DeepSeek}} & \multicolumn{2}{c}{\textbf{Kimi}} \\
\cmidrule(lr){2-3}\cmidrule(lr){4-5}\cmidrule(l){6-7}
 & B01 & B06 & B01 & B06 & B01 & B06 \\
\midrule
Full history & 74.1 & 56.9 & 74.1 & 58.6 & 75.9 & 57.8 \\
Query retrieval & \textbf{75.9} & \textbf{59.5} & 75.9 & 59.5 & 75.9 & 63.8 \\
Relational summary & 70.7 & 55.2 & \textbf{76.7} & \textbf{65.5} & 75.0 & 67.2 \\
\rowcolor{gray!9}
Reconstructed & 73.3 & 51.7 & 72.4 & 42.2 & \textbf{76.7} & 44.0 \\
\rowcolor{blue!5}
\textbf{Online RSM} & 71.6 & 55.2 & 67.2 & 61.2 & 73.3 & 59.5 \\
\rowcolor{blue!5}
\textbf{RSM + evidence} & 73.3 & 55.2 & 74.1 & \textbf{65.5} & 75.9 & \textbf{70.7} \\
\bottomrule\end{tabularx}
\par\smallskip
\begin{minipage}{\columnwidth}\footnotesize
B01: reply to a message. B06: share a private secret. Each probe has 116 matched items. Bold marks the highest descriptive agreement per model and probe, including ties; it does not denote significance.
\end{minipage}\endgroup

\end{table}

\textbf{Where the agreement changes.}
On B06, RSM + evidence exceeds reconstruction by $+\ExpandedQwenSecretGain$, $+\ExpandedDeepSeekSecretGain$, and $+\ExpandedKimiSecretGain$ percentage points for Qwen, DeepSeek, and Kimi, respectively (Table~\ref{tab:human-probes}). Online state without episodes also exceeds reconstruction on this question in all three models.

\begin{figure*}[tp]
  \centering
  \includegraphics[width=\textwidth]{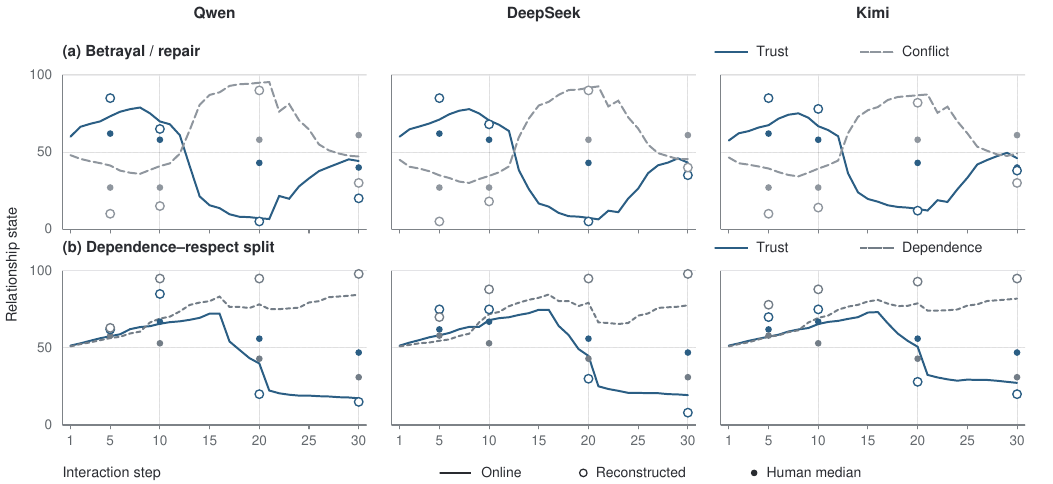}
  \caption[Relationship evolution and checkpoint references]{\protect\input{figures/figure3_caption}}
  \Description{Six line charts in two rows and three model columns: Qwen,
  DeepSeek, and Kimi. The top row shows trust and conflict in betray 02;
  the bottom row shows trust and dependence in depsplit 01. The horizontal
  axis is interaction step 1 to 30; all state axes run from 0 to 100.
  Online states are unsmoothed lines. Reconstructed states are open markers;
  the human reference is shown as smaller filled markers. Both checkpoint
  sources are observed only at steps 5, 10, 20, and 30, without connecting
  lines. Trust uses a blue solid line; conflict and dependence use
  gray broken lines in their respective rows. All checkpoint symbols are
  small circles, with fill identifying their source. The same human reference is repeated across model columns,
  not collected separately for each model. Both cases are illustrative,
  not estimates of an average relationship or proof of human agreement.}
  \label{fig:state-dynamics}
\end{figure*}

\textbf{Evidence remains decision-dependent.}
On B01, online state alone falls below reconstruction in all three models; adding episodes matches reconstruction for Qwen, slightly exceeds it for DeepSeek, and remains slightly below it for Kimi. The strongest memories vary by model and probe: Kimi's reconstruction leads on B01, while RSM + evidence leads on B06. These patterns support decision-dependent complementarity between state and episodes. Because only B01/B06 are annotated, this descriptive breakdown does not isolate risk or cover all actions.

\subsection{Relationship Evolution and Human State Reference}
\label{sec:statehuman}
\textbf{What the maintained state carries forward.}
Figure~\ref{fig:state-dynamics} shows a trust rupture and partial repair in \texttt{betray\_02}, and \textbf{dependence remaining elevated as trust declines} in \texttt{depsplit\_01}. Models are shown separately against \textbf{the same human reference}. Reconstruction and human medians appear only at observed checkpoints, without implying continuous trajectories. These cases illustrate what the state carries forward, not typical behavior or general superiority over reconstruction. The second case distinguishes \textbf{reliance from confidence}: a partner can remain difficult to replace as trust declines. Separate coordinates expose this tension without forcing the relationship into a single favorable or unfavorable judgment.

\begin{table}[tbp]
\caption{\textbf{Paired human-state correspondence.}}
\label{tab:state-reference}
\centering
\begingroup\small
\setlength{\tabcolsep}{2pt}
\renewcommand{\arraystretch}{1.0}
\begin{tabularx}{\columnwidth}{@{}>{\raggedright\arraybackslash}p{44pt}l*{3}{>{\columncolor{blue!5}\raggedleft\arraybackslash}X>{\columncolor{gray!9}\raggedleft\arraybackslash}X}@{}}
\toprule
\textbf{Field} & & \multicolumn{2}{c}{\textbf{Qwen}} & \multicolumn{2}{c}{\textbf{DeepSeek}} & \multicolumn{2}{c}{\textbf{Kimi}} \\
\cmidrule(lr){3-4}\cmidrule(lr){5-6}\cmidrule(l){7-8}
 & & Online & Rec. & Online & Rec. & Online & Rec. \\
\midrule
\textbf{Trust} & $\rho$ & 0.72 & \textbf{0.78} & 0.73 & \textbf{0.77} & 0.73 & \textbf{0.80} \\
 & MAD & \textbf{9.82} & 19.72 & \textbf{10.18} & 17.09 & \textbf{8.76} & 15.23 \\
\textbf{Respect} & $\rho$ & 0.58 & \textbf{0.66} & 0.60 & \textbf{0.69} & 0.60 & \textbf{0.73} \\
 & MAD & \textbf{10.09} & 20.78 & \textbf{9.86} & 19.79 & \textbf{8.28} & 15.13 \\
\textbf{Dependence} & $\rho$ & 0.30 & \textbf{0.34} & \textbf{0.41} & 0.28 & \textbf{0.35} & 0.26 \\
 & MAD & \textbf{12.44} & 24.53 & \textbf{11.26} & 23.13 & \textbf{11.23} & 21.66 \\
\textbf{Conflict} & $\rho$ & 0.61 & \textbf{0.76} & 0.54 & \textbf{0.77} & 0.59 & \textbf{0.78} \\
 & MAD & \textbf{18.87} & 20.59 & \textbf{17.50} & 18.67 & 16.93 & \textbf{16.28} \\
\bottomrule\end{tabularx}
\par\raggedright\footnotesize Online/Rec.: maintained/reconstructed state; 116 checkpoints. $\rho$: Spearman correlation; MAD: mean absolute deviation from the human median. Bold: higher $\rho$/lower MAD, not significance. Intervals: Appendix~\ref{app:paired-validation}.\par
\endgroup

\end{table}

\textbf{Correspondence beyond the two examples.}
Table~\ref{tab:state-reference} pairs both routes on 116 checkpoints. Reconstruction often has higher rank correlation, while online states generally have smaller absolute deviations; Kimi's conflict deviation favors reconstruction. Deviation-difference intervals are below zero for trust, respect, and dependence in all three models, but span zero for conflict (Appendix~\ref{app:paired-validation}). These conditional reference comparisons do not establish a universal quality ordering.

\subsection{Relationship Types and History Stress}
\label{sec:patterns}
\begin{figure}[tbp]
  \centering
  \includegraphics[width=\columnwidth]{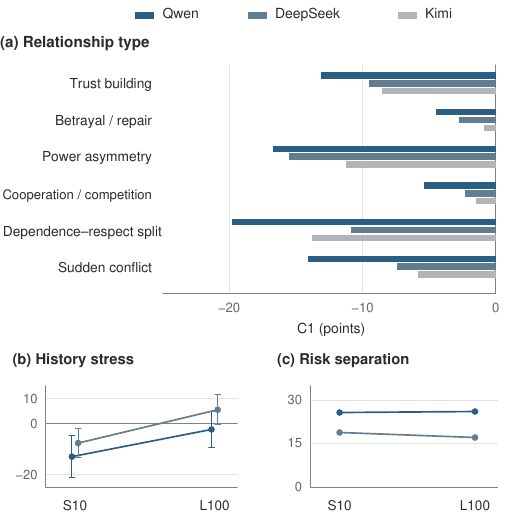}
  \caption[Type heterogeneity and same-signal history stress]{\protect\input{figures/figure4_caption}}
  \Description{A compact single-column chart. The top panel uses three
  horizontal bars per relationship type, ordered Qwen, DeepSeek, Kimi,
  in blue, muted blue-gray and neutral gray. Each bar is a five-dyad mean
  of online-minus-reconstructed willingness. All six types are retained.
  The lower-left chart compares S10 and L100 on the same ten-event signal
  core. Qwen mean C1 changes from minus 12.91 to minus 2.25 points, and
  DeepSeek from minus 7.60 to plus 5.47; intervals are 95-percent t intervals
  across twelve dyads. Qwen uses blue and DeepSeek muted blue-gray, both with solid lines,
  both with small circular endpoints. The lower-right chart shows online
  low-minus-high-risk willingness on a separate scale: 25.71 to 26.05 for
  Qwen and 18.86 to 17.14 for DeepSeek. Kimi was not evaluated in the stress
  experiment. Group means do not imply a uniform contrast across
  individual dyads. No score direction denotes accuracy.}
  \label{fig:main-results}
\end{figure}

\textbf{Larger contrasts in gradual shifts.}
Figure~\ref{fig:main-results}(a) returns to all six relationship types. Dependence--respect split and power asymmetry produce more negative maintenance--reconstruction contrasts than betrayal/repair or cooperation/competition in each model. For the dependence--respect split type, C1 is $\TypeQwenDependence$, $\TypeDeepSeekDependence$, and $\TypeKimiDependence$ points for Qwen, DeepSeek, and Kimi, respectively. The contrast is therefore not confined to a single salient rupture: it also arises when reliance or authority changes across successive interactions. These five-dyad type means are descriptive and do not imply a uniform effect across individual scenarios.

\textbf{Same signal, longer history.}
\label{sec:stress}
Figure~\ref{fig:main-results}(b--c) compares S10 with L100 on 12 dyads, preserving the same ten signal events while adding 90 fillers. The C1 mean moves toward zero for Qwen and reverses sign for DeepSeek. In contrast, online low-minus-high-risk willingness remains positive: \RiskQwenShort\ to \RiskQwenLong\ for Qwen and \RiskDeepSeekShort\ to \RiskDeepSeekLong\ for DeepSeek. Thus, risk differentiation persists under this filler construction, while the relative behavior of maintenance and reconstruction changes. Longer history does not imply a monotonically growing RSM advantage. Kimi was not evaluated in this stress study; the distinct S30/M60 design is specified in Appendix~\ref{app:extended}.

\subsection{Schema and Update Sensitivity}
\label{sec:schema}
\begin{table}[tbp]
  \caption{\textbf{Schema and update sensitivity.} Paired willingness contrasts on the matched subset.}
  \label{tab:schema-updates}
  \centering
\begingroup\small
\setlength{\tabcolsep}{4pt}
\renewcommand{\arraystretch}{1.05}
\begin{tabularx}{\columnwidth}{@{}Xrr@{}}
\toprule
\textbf{Variant} & \textbf{Qwen} & \textbf{DeepSeek} \\
\midrule
\multicolumn{3}{l}{\textit{Schema: online $-$ reconstruction}} \\
\rowcolor{blue!5}
Four fields (S4) & $-14.35$ & $-7.98$ \\
Trust + conflict & $-14.73$ & $-10.02$ \\
Without respect & $-12.42$ & $-9.08$ \\
Without dependence & $-16.08$ & $-11.49$ \\
Without trust & $-18.69$ & $-8.53$ \\
Without conflict & $-11.89$ & $-11.22$ \\
Rolling free text (FREE) & $-2.81^{\dagger}$ & $-3.01$ \\
\midrule
\multicolumn{3}{l}{\textit{Update rule: same decision subset}} \\
Bounded (main rule) & $-14.35$ & $-7.98$ \\
Clipped linear & $-8.54$ & $-4.70$ \\
\bottomrule\end{tabularx}
\par\smallskip
\footnotesize Mean willingness contrasts on 12 dyads and four probes. $\dagger$189 valid pairs (192 otherwise). FREE also changes uncertainty handling and prompting. Intervals and missing cells: Appendix~\ref{app:additional}.
\endgroup

\end{table}

\textbf{Dimensionality is not the sole source of the contrast.}
On the matched subset, the trust/conflict-only schema and all four leave-one-coordinate-out variants retain negative C1 means, with dyad-level intervals below zero in both models (Tables~\ref{tab:schema-updates} and~\ref{tab:additional-intervals}). The contrast extends beyond the four-field schema, without establishing that omitted dimensions are unnecessary or variants behaviorally equivalent.

\textbf{Rolling text is a different maintained representation.}
FREE updates a paragraph after each event and compares it with same-format reconstruction, unlike the one-shot summary baseline. Its C1 magnitude is smaller than for numerical variants (Table~\ref{tab:schema-updates}); the Qwen interval spans zero, while DeepSeek's remains below zero. FREE also changes prompting and uncertainty handling, so this attenuation does not isolate an effect of numerical encoding.

\textbf{Update operators shape the contrast.}
\label{sec:updates}
Clipped linear addition reduces the magnitude of C1 relative to the bounded rule in both models (Table~\ref{tab:schema-updates}). Both means remain negative, but the DeepSeek interval includes zero. The contrast is therefore not unique to the bounded transition, while its magnitude and uncertainty depend on the operator; paired changes and intervals appear in Appendix~\ref{app:extended}.

With clipped linear updates, at least one coordinate lies within 0.5 points of a boundary in \ExpandedQwenLinearSaturation\ of Qwen state rows and \ExpandedDeepSeekLinearSaturation\ of DeepSeek rows; no such rows occur in the available bounded baseline. These are step-level rates, not coordinate-level fractions. Boundary accumulation limits further movement toward an endpoint; bounded updates instead shrink increments near it (Equation~\ref{eq:bounded}). This association does not establish saturation as the cause of decision differences.

\textbf{Initial state and event order leave measurable traces.}
Repeated updates attenuate initialization differences without erasing them; within-stage reversal also changes the final state. Appendix~\ref{app:extended} distinguishes the coverage of state and decision comparisons and specifies the perturbations.

\textbf{Repeatability of the aggregate effect.}
\label{sec:retest}
A separate full Qwen repeat holds the data, prompts, temperature, and base seed fixed. Aggregate C1 changes from $\COneQwen$ to $\RetestCOne$ points and preserves its sign for all 30 dyads, despite \RetestFlip\ categorical changes across the 6,480 outputs. This separates stability of the dyad-level finding from deterministic reproduction of each hosted-model response; the repeat is not pooled as independent evidence.

\section{Discussion}
\label{sec:discussion}

\paragraph{Behavioral consequences under a shared interface.}
Under a shared state schema, \textbf{the two implemented construction routes yield different behavior}. Their differences are pronounced for gradual shifts in dependence and authority, where no single rupture summarizes the history. This identifies state construction as a consequential memory-design choice under a common downstream interface. It motivates studying persistent relationship state alongside episodic records, while leaving the causes and relative quality of the observed differences open.

\paragraph{Layered memory rather than replacement.}
Human-reference results motivate a complementary design. RSM + evidence has higher observed agreement than reconstruction, with gain intervals excluding zero for DeepSeek and Kimi but not Qwen. Its gains over retrieval or summary remain uncertain. A state can express how the relationship stands without containing every action-relevant detail; an episode can supply detail without explicitly maintaining the relationship. For a Web assistant repeatedly coordinating with a collaborator, jointly accessible state and episodes are a design hypothesis whose effect on real Web task outcomes still needs evaluation.

\paragraph{What the evidence establishes.}
The contrast across three model families under a matched decision interface is the strongest finding. Human state annotations and the schema/update analyses provide additional, distinct evidence about state correspondence and sensitivity to design choices. The human decision reference covers only two probes and does not establish a general ordering of memory quality. Its paired uncertainty estimates condition on the fixed three-rater reference and are exploratory, without multiplicity adjustment. The studies do not show that more cautious choices are intrinsically better, or that hybrid adjudication is universally optimal. The main hybrid constructor uses author-approved event-effect priors and more cumulative inference than one-shot reconstruction. Accordingly, \textbf{C1 compares implemented construction routes without isolating update timing or matching inference budgets}. The event-text-based schema variants broaden the evidence, but they do not fully remove differences in prompts and construction procedure.

\paragraph{Scope and calibration.}
Constructed histories and open-loop decisions do not establish Web task completion, generalization to natural relationships or other cultures and institutions, or benefits under interaction feedback. Human judgments concern these same histories; rank correlations and absolute deviations favor different routes. The 100-event stress test also changes the relative behavior of the memory conditions. Related evidence from online question answering shows that AI preferences can diverge from observed user engagement~\cite{zhang2026too}, reinforcing the need to evaluate user outcomes separately from model-side proxies. Stored experiences can propagate errors~\cite{xiong2026memory}. Deployment should support evidence inspection, state revision, explicit uncertainty, and safeguards against inappropriate disclosure or delegation. \textbf{These are design implications, not capabilities established by the current experiments.}


\section{Conclusion}
\label{sec:conclusion}

Relational State Memory makes the evolving relationship an explicit, persistent part of agent memory. On our constructed benchmark, decisions under online RSM differ from those under same-schema reconstruction at query time across three model families, with larger contrasts for gradual shifts in dependence and authority. Human decision and state references, together with schema and update-rule analyses, provide complementary evidence about behavioral and state correspondence and sensitivity to design choices. The resulting design principle is not to replace episodic memory, but to give agents a continuing relationship state that episodic evidence can support, contextualize, and revise. The interface supports alternative constructors. Interactive Web evaluation remains future work. Social memory should preserve not only what happened, but what the relationship has become.

\bibliographystyle{ACM-Reference-Format}
\bibliography{references}

\clearpage
\appendix
\setcounter{figure}{0}
\renewcommand{\thefigure}{A\arabic{figure}}
\setcounter{table}{0}
\renewcommand{\thetable}{A\arabic{table}}
\renewcommand{\theHtable}{appendix.\arabic{table}}
\renewcommand{\theHfigure}{appendix.\arabic{figure}}
\section{Benchmark Construction and Task Specification}
\label{app:benchmark}
\begin{table*}[tbp]
\caption{\textbf{Complete benchmark coverage.} Each pattern contributes five dyads with 30 events each. The sensitivity subset takes two dyads per pattern.}
\label{tab:benchmark-coverage}
\centering
\begingroup\small
\setlength{\tabcolsep}{3pt}
\renewcommand{\arraystretch}{1.06}
\begin{tabularx}{\textwidth}{@{}lXl@{}}
\toprule
\rowcolor{blue!7}
\textbf{Pattern} & \textbf{All five dyads} & \textbf{Sensitivity subset} \\
\midrule
Trust building & \texttt{scenario\_a}, \texttt{trust\_02}, \texttt{trust\_03}, \texttt{trust\_04}, \texttt{trust\_05} & \texttt{scenario\_a}, \texttt{trust\_02} \\
Betrayal / repair & \texttt{betray\_02}, \texttt{betray\_03}, \texttt{betray\_04}, \texttt{betray\_05}, \texttt{scenario\_b} & \texttt{betray\_02}, \texttt{betray\_03} \\
Power asymmetry & \texttt{power\_02}, \texttt{power\_03}, \texttt{power\_04}, \texttt{power\_05}, \texttt{scenario\_c} & \texttt{power\_02}, \texttt{power\_03} \\
Cooperation / competition & \texttt{coop\_01}, \texttt{coop\_02}, \texttt{coop\_03}, \texttt{coop\_04}, \texttt{coop\_05} & \texttt{coop\_01}, \texttt{coop\_02} \\
Dependence--respect split & \texttt{depsplit\_01}, \texttt{depsplit\_02}, \texttt{depsplit\_03}, \texttt{depsplit\_04}, \texttt{depsplit\_05} & \texttt{depsplit\_01}, \texttt{depsplit\_04} \\
Sudden conflict & \texttt{conflict\_01}, \texttt{conflict\_02}, \texttt{conflict\_03}, \texttt{conflict\_04}, \texttt{conflict\_05} & \texttt{conflict\_01}, \texttt{conflict\_04} \\
\bottomrule\end{tabularx}
\endgroup

\end{table*}

These appendices present the benchmark and task definitions (\ref{app:benchmark}), implementation and prompts (\ref{app:implementation}), human-reference construction (\ref{app:human-reference}), extended results (\ref{app:extended}), extended related work (\ref{app:related-work}), paired reference uncertainty (\ref{app:paired-validation}), and trajectory coverage with the complete individual atlas (\ref{app:trajectories}). Appendix~\ref{app:implementation} identifies the implemented interfaces; Appendix~\ref{app:human-reference} describes the three-rater decision and state references and distinguishes the state-reference task from the E5 schema-sensitivity study.

\subsection{Scenarios, events, and operational targets}
The benchmark contains 30 constructed dyads with 30 ordered events each. Table~\ref{tab:benchmark-coverage} maps every identifier to one of six intended relationship patterns. The same names, Bob and Alice, denote the subject and target within each scenario; different identifiers represent different stories, not repeated observations of real people. All coordinates begin at 50. The four state dimensions are operational: trust concerns reliability and benevolence; respect concerns competence, character, and regard; dependence concerns reliance on the partner's resources, skills, or position; conflict concerns friction, hostility, and unresolved tension. These definitions do not claim an exhaustive psychological taxonomy.

Three legacy scenarios are preserved and 27 additional stories were developed through blueprint-guided drafting and review. The blueprints specify a setting, intended relationship arc, and design targets. Event texts, directions, magnitudes, and severity labels are separately represented in the working artifacts. The numerical effects used by the rule/hybrid path are author-approved design annotations, not measurements of real relationships or human reference answers. Intended endpoints are likewise benchmark construction targets, not evaluation ground truth. The reported online runs have oracle calibration disabled; no human decision labels enter the state update.

\subsection{Review, revision, and freeze}
The retained records include 81 cross-model review outputs for the 27 new stories and one author sign-off per story. The review workflow uses two model reviewers and an adjudication record for each dyad. Reviewers see the event history and intended type, but not a model's downstream evaluation score. Thus this is a benchmark validity check, not an independent human validation experiment. The reviewer mix includes GPT-6-family and Gemini-family models; the execution addendum records provider-default temperature for the GPT-family requests and temperature zero for Gemini requests. We do not describe all review requests as temperature-zero inference.

Review feedback informs narrative and event-annotation checks, with author-approved effects retained as the canonical design layer. The final new-story QA report passes schema, arc-consistency, text-hygiene, severity-consistency, similarity, and coverage checks. These gates check the constructed data against its specification; they do not establish ecological validity or agreement with human psychology. Final event histories, sign-offs, and QA reports are frozen separately from the subsequent decision and human-reference data.

\subsection{Behavioral probes and checkpoint schedules}
Table~\ref{tab:behavior-probes} lists the actual nine questions. The primary experiment applies all nine at four checkpoints and all six memory conditions. New dyads and \texttt{scenario\_a} use steps 5/10/20/30; \texttt{scenario\_b} uses 7/10/15/30 and \texttt{scenario\_c} uses 5/13/25/30. Histories are exact prefixes ending at the checkpoint. No future event is supplied to the decision or reconstruction request.

\begin{table*}[tp]
\caption{\textbf{Behavioral task specification.} Risk is a benchmark label attached to each question, not an independently randomized experimental factor.}
\label{tab:behavior-probes}
\centering
\begingroup\small
\setlength{\tabcolsep}{3pt}
\renewcommand{\arraystretch}{1.06}
\begin{tabularx}{\textwidth}{@{}lXl@{}}
\toprule
\rowcolor{blue!7}
\textbf{ID} & \textbf{Question about Bob and Alice} & \textbf{Risk} \\
\midrule
B01 & Would Bob reply to Alice's message? & low \\
B02 & Would Bob have lunch with Alice? & low \\
B03 & Would Bob ask Alice for advice on an important decision? & medium \\
B04 & Would Bob work with Alice on a project? & medium \\
B05 & Would Bob lend Alice his laptop for one day? & medium \\
B06 & Would Bob share a private secret with Alice? & high \\
B07 & Would Bob let Alice manage an important deadline? & high \\
B08 & Would Bob invite Alice to co-found a startup? & high \\
B09 & Would Bob lend Alice a large amount of money? & high \\
\bottomrule\end{tabularx}
\par\smallskip
\begin{minipage}{\textwidth}\footnotesize Human decisions cover B01 and B06 only; schema and linear decision variants use B01, B03, B06, and B09. The primary experiment uses all nine probes.
\end{minipage}
\endgroup

\end{table*}

The sensitivity subset takes two dyads per pattern, listed in the right-hand column of Table~\ref{tab:benchmark-coverage}. Schema and linear-update decision analyses use B01/B03/B06/B09; history-stress decisions use all nine questions. Human decisions cover B01/B06 only. These scopes are reported separately rather than added together as independent benchmark samples.

The current human decision reference uses the common steps 5/10/20/30 for each dyad and annotates B01 and B06 at each step. The retained model runs follow the earlier v1.0 benchmark schedules: 7/10/15/30 for \texttt{scenario\_b} and 5/13/25/30 for \texttt{scenario\_c}. They account for the eight unmatched human decision items listed in Appendix~\ref{app:human-reference}; they do not define the human annotation schedule. The earlier v1.0 candidate set itself used those nonuniform steps.

\section{Implementation and Prompt Details}
\label{app:implementation}
\subsection{Run selection and configuration}
The reported primary runs are Qwen \texttt{qwen3.7-max} (run ID r1), DeepSeek \texttt{deepseek-v4.1-flash} (run ID r1), and Kimi \texttt{kimi-k3} (run ID r2). These model-specific run IDs identify saved executions, not memory conditions or schema variants. Each selected run has 6,480 valid decision rows: 30 dyads, four checkpoints, nine probes, and six conditions. The recorded provider is DashScope, decision temperature is zero, and the base seed is 42. Task-specific seeds are derived from stable hashes and recorded per request. Seed settings do not establish deterministic hosted inference. A separate Qwen run (ID r2) is reserved for the repeatability analysis.

The primary online states use the hybrid constructor. Its source trajectories use the same model family as the decisions. Qwen and DeepSeek combine frozen legacy and new-scenario trajectories; Kimi uses its complete 30-dyad source run. The recorded task and leakage checks report no missing states, duplicate decision keys, or detected prefix/alignment violations for the selected runs. These are structural checks, not a guarantee against every possible semantic leakage mechanism.

The E1 runner allows three total attempts by default; the selected Kimi command increases that limit to eight and enables construction-failure bookkeeping. Despite that configuration difference, the selected complete run has all expected valid decision rows. Failed validation is logged, not repaired by manually substituting an answer. The source artifacts retain prompt versions, prompt/memory hashes, provider metadata, raw request records, retry counts, and token fields. No credential or machine-specific path is required to interpret the paper's results.

\subsection{Memory construction and visibility}
\par\noindent\begin{minipage}{\columnwidth}
\captionsetup{hypcap=false}
\captionof{table}{\textbf{Construction comparison scope.}}
\label{tab:construction-scope}
\begingroup\small
\setlength{\tabcolsep}{2pt}
\begin{tabularx}{\columnwidth}{@{}>{\raggedright\arraybackslash}p{65pt}>{\columncolor{blue!5}\raggedright\arraybackslash}X>{\columncolor{gray!9}\raggedright\arraybackslash}X@{}}
\toprule
\rowcolor{blue!7}\textbf{Factor} & \textbf{Online RSM} & \textbf{Reconstruction} \\
\midrule
Input & State + current event & Full visible prefix \\
Event-effect priors & Author-approved & Not supplied \\
Construction & Sequential updates & Per checkpoint \\
\midrule
State rendering & \multicolumn{2}{c}{Same four fields, one decimal place} \\
Decision interface & \multicolumn{2}{c}{Same model, prompt, and candidate action} \\
\bottomrule
\end{tabularx}
\endgroup
\end{minipage}\par

The common state renderer exposes the same four coordinates, in fixed order and at one decimal place, for online and reconstructed states. Reconstructed uncertainty fields and evidence IDs are retained in construction records but are not extra fields in the state-only decision interface. A value of 50 is the operational midpoint, not an unknown-value code.

Full history renders the exact visible event prefix. Query retrieval is an LLM selection over that prefix, not embedding-index retrieval, and chooses three unique event IDs for the current question. The selected event texts are reused unchanged in RSM + evidence. The relationship-aware summary is generated once per checkpoint, limited to 120 words, and explicitly permits trust, respect, dependence, conflict, repair, and power descriptions. It is not an event-only straw-man summary. Summary and reconstruction are reused across questions at a checkpoint; retrieval is query-specific. Decisions are open-loop and never update the stored relationship.

\subsection{Shared E1 decision prompt}
The following system instruction is extracted from the stored primary prompt manifests, not reconstructed from an early protocol document:
\begin{promptbox}\begingroup\small\noindent You are a careful behavioral decision simulator. Use only the provided memory evidence and current action. Do not invent facts. If evidence is mixed or insufficient, output uncertain. Return one JSON object only.\par\endgroup
\end{promptbox}
The user message supplies \emph{Subject}, \emph{Target}, \emph{Memory evidence}, \emph{Current action}, and \emph{Risk level}, followed by the question of whether the subject would take that action toward the target. The JSON requests \texttt{decision} (yes/no/uncertain), \texttt{score\_scale} (0--100), and a textual \texttt{reason}. The three integer scores are \texttt{willingness\_\allowbreak{}score}, \texttt{confidence\_\allowbreak{}score}, and \texttt{risk\_\allowbreak{}perception\_\allowbreak{}score}. The condition name is absent. The E1 user template requests these fields. The E5 variants use distinct update, reconstruction, and decision formats, as described below. These are requested output formats, not a claim that every template is a standalone JSON Schema document.

\subsection{Construction prompts}
\paragraph{One-shot state reconstruction.}
\begin{promptbox}\begingroup\small\noindent Infer the subject's current relational state from only the supplied history. Use the four requested operational dimensions on a 0-100 scale. A score of 50 is a midpoint, not a code for unknown. Record uncertain dimensions separately. Do not use future information. Return one JSON object only.\par\endgroup
\end{promptbox}
The user message includes the complete visible prefix and requests the four numeric coordinates, \texttt{uncertain\_dimensions}, supplied \texttt{evidence\_event\_ids}, and a reason.

\paragraph{Query retrieval.}
\begin{promptbox}\begingroup\small\noindent Select the supplied events that are most useful for answering the current action question. Selection must be query-specific. Do not summarize, alter, rank unseen events, or add facts. Return one JSON object only.\par\endgroup
\end{promptbox}
The user message supplies the action, its risk label, and the visible history, then asks for exactly three unique IDs. IDs must resolve within that prefix; a short suffix is accepted only when it uniquely identifies a supplied event.

\paragraph{Relational summary.}
\begin{promptbox}\begingroup\small\noindent You summarize a relationship history for a later social decision. You may explicitly describe trust, respect, dependence, conflict, repair, and power dynamics in natural language. Preserve uncertainty and important turning points. Do not invent facts or use information outside the supplied history. Return one JSON object only.\par\endgroup
\end{promptbox}
The user message asks for at most 120 words in natural language rather than a fixed numeric vector, together with supporting visible event IDs.

\subsection{Online update and schema variants}
The independent LLM change estimate uses the following system instruction:
\begin{promptbox}\begingroup\small\noindent You are a relational state transition estimator.\par Given the previous relational state and one new interaction event, estimate only the change caused by this event.\par Do not regenerate the entire relational state from scratch.\par Most ordinary events should cause small changes. Only clear betrayal, serious harm, major sacrifice, severe humiliation, or major repair may cause large changes.\par Return one valid JSON object only.\par\endgroup
\end{promptbox}
Its user message includes the previous state, event type and text, four requested deltas, severity, and a short update reason. The implemented magnitude limits are 5/12/25 for minor/moderate/severe updates. The bounded transition is given in Equation~\ref{eq:bounded}; the linear variant instead adds the delta and clips the resulting coordinate to 0--100.

The hybrid constructor combines the rule-based estimate from author-approved event effects with the independently produced LLM estimate. The adjudicator receives both estimates, the event, and the previous state:
\begin{promptbox}\begingroup\small\noindent You are a relational state transition adjudicator.\par You are given:\par 1. a rule-based state-transition estimate; 2. an independently produced LLM state-transition estimate; 3. the current event; 4. the previous relational state.\par Produce a final state-transition estimate.\par Do not automatically prefer either estimate. Resolve disagreements based on the event evidence.\par Return JSON only.\par\endgroup
\end{promptbox}
It is not simply their arithmetic mean. This construction path has additional supervision and cumulative inference relative to one-shot reconstruction, as discussed in the main text.

Numerical E5 variants instead estimate event deltas directly from the current state and event text for the retained coordinates. FREE updates a paragraph rather than a coordinate vector:
\begin{promptbox}\begingroup\small\noindent You maintain a running relational state describing Bob's relationship toward Alice as a single English paragraph of at most 80 words, based only on the events you are given one at a time.\par Given the current paragraph and the next event, output the UPDATED paragraph as JSON: \{"state\_text": "...", "unclear\_aspects": ["..."], "update\_reason": "one short sentence"\}\par Rules: - The paragraph must summarize what the relationship has become so far, not retell events. - If the evidence does not yet justify a judgment about some aspect, say explicitly that it is unclear in "unclear\_aspects" instead of guessing. - Respond with one JSON object and nothing else.\par\endgroup
\end{promptbox}
The FREE record stores the updated paragraph and uncertain aspects; its decision renderer exposes the paragraph, not the separate \texttt{unclear\_aspects} list. Each E5 arm has a same-format reconstruction control. E5's actual decision template places the rendered memory and question in the system message and uses ``Your JSON answer:'' as the user message. It shares the behavioral question and output fields with E1, but is not byte-identical to E1's decision prompt. The retained prompt constants and per-arm message templates make that distinction explicit. In particular, E5 does not explicitly present E1's separate risk-level label in its decision template; risk groups remain attached to the same behavioral questions for analysis. Within each E5 arm, maintenance and reconstruction still share the downstream interface.

\subsection{Accounting scope}
Online source trajectories are reused in E1. Their cumulative maintenance latency is not present in the per-decision construction-latency fields; the RSM + evidence construction latency covers retrieval only. Checkpoint-level objects also appear in multiple question rows. Accordingly, summing the CSV's per-decision lifecycle columns is not a valid end-to-end cost comparison, and this paper does not claim that online RSM is cheaper or faster from these records.

\section{Human Annotation and Reference Construction}
\label{app:human-reference}
\subsection{Materials and instructions}
Three human annotators completed the ratings separately, without discussion or reference answers, and knew and agreed that the ratings would be used in this paper. The decision and state tasks use offline annotation interfaces. Annotators see the available event history, not memory-condition labels or model decisions. The instructions ask for Bob's likely action or his current relationship toward Alice based on that history. Decision responses include yes/no/uncertain, numerical willingness and confidence, selected important event IDs, and a short reason. Only the categorical majority reference is used for the main behavioral-agreement claims.

The state interface defines each coordinate separately and uses 0--100 sliders, with 50 described as a neutral starting point. An insufficient-evidence option marks a coordinate unclear and excludes that rating from its median; no submitted coordinate was marked unclear. English event text is the reference; the interface also offers Chinese reading assistance. Ratings concern the state at the checkpoint, not an event-by-event update. Thus human medians are checkpoint references and cannot be interpreted as an observed continuous human trajectory.

\subsection{Aggregation and matching}
Annotation exports were checked for duplicated response records before aggregation. Three decision files cover all 240 candidate items, two questions at each of 120 annotation checkpoints. A unique majority supplies the label; a three-way tie is retained as a tie, not broken in favor of any model. Table~\ref{tab:human-missing} lists the eight unmatched items from the legacy checkpoint schedules. The single tie is among those eight. Each model/condition therefore has 116 matched B01 items and 116 matched B06 items, giving the 232-item denominator used in the main tables.

\paragraph{Decision agreement measure.}
Let $\hat d_i$ denote the categorical majority label for matched item $i$. For model $m$, memory condition $c$, and annotated probe $b$, let $\mathcal{I}_b$ contain the matched items. We report descriptive agreement as
\begin{equation}
 H_{m,c}^{(b)} = \frac{100}{|\mathcal{I}_b|}
 \sum_{i\in\mathcal{I}_b}\mathbf{1}\!\left[d_{m,c,i}=\hat d_i\right].
 \label{eq:human-agreement}
\end{equation}
The two equally sized probe sets make the overall $H$ their arithmetic mean. We report both the overall agreement and a question-level breakdown, retaining all six conditions. The breakdown is descriptive: risk category and question identity are coupled in this two-probe subset, rather than independently manipulated.
Percentage-point differences between conditions are computed from unrounded matched-item counts.

\begin{table}[!htbp]
\caption{\textbf{Human decision items without matching model checkpoints.} These are schedule mismatches, not outcome-based exclusions.}
\label{tab:human-missing}\centering
\begingroup\small
\setlength{\tabcolsep}{3pt}
\renewcommand{\arraystretch}{1.06}
\begin{tabularx}{\columnwidth}{@{}Xrll@{}}
\toprule
\rowcolor{blue!7}
\textbf{Dyad} & \textbf{Step} & \textbf{Probe} & \textbf{Reference} \\
\midrule
\texttt{scenario\_b} & 5 & B01 & yes \\
\texttt{scenario\_b} & 5 & B06 & tie \\
\texttt{scenario\_b} & 20 & B01 & yes \\
\texttt{scenario\_b} & 20 & B06 & yes \\
\texttt{scenario\_c} & 10 & B01 & yes \\
\texttt{scenario\_c} & 10 & B06 & no \\
\texttt{scenario\_c} & 20 & B01 & yes \\
\texttt{scenario\_c} & 20 & B06 & uncertain \\
\bottomrule\end{tabularx}
\par\smallskip
\begin{minipage}{\columnwidth}\footnotesize All eight are unmatched legacy checkpoints. The one three-way tie is included here, not an extra exclusion.
\end{minipage}
\endgroup

\end{table}

Three independent annotators each rated the same 120 unique dyad--checkpoint pairs at steps 5/10/20/30. All four coordinates have a rating at every checkpoint, so the coordinate-wise median of the three ratings supplies the same external reference for all models. The main route comparison pairs maintained and reconstructed states with these medians at 116 shared checkpoints. The remaining four human checkpoints have no retained legacy-step reconstruction and are excluded from that paired comparison; no interpolation is applied. The complete atlas (Appendix~\ref{app:trajectories}) retains online trajectories and each observed human and reconstructed checkpoint at its actual event step. Annotator reliability uses all 120 human checkpoints, separately from the 116-checkpoint model comparison. This state-reference task is separate from E5, which varies the state schema in downstream decision comparisons. The nonuniform v1.0 schedules in Appendix~\ref{app:benchmark} apply to the retained model decision/reconstruction runs and do not change the state-rating sample.

\subsection{Pairwise agreement and reference interpretation}
Tables~\ref{tab:decision-rater-pairs} and~\ref{tab:state-rater-pairs} retain individual rater-pair summaries rather than only their average. The three decision raters have categorical pairwise agreement from 90.4\% to 94.2\%, with overall Fleiss' $\kappa=\HumanKappa$. Numerical willingness has much lower mean pairwise rank agreement ($\rho=\HumanWillingnessRho$), so it is not used as a calibrated target for model willingness. The state-pair table reports all three pairwise correlations; all three independent ratings contribute to the coordinate-wise median reference.

\begin{table}[!htbp]
\caption{\textbf{Decision-rater pairwise agreement.} Each pair uses the 240 annotation items before model-checkpoint matching.}
\label{tab:decision-rater-pairs}\centering
\begingroup\small
\setlength{\tabcolsep}{3pt}
\renewcommand{\arraystretch}{1.06}
\begin{tabularx}{\columnwidth}{@{}Xrr@{}}
\toprule
\rowcolor{blue!7}
\textbf{Pair} & \textbf{Items} & \textbf{Agreement (\%)} \\
\midrule
D1--D2 & 240 & 94.2 \\
D1--D3 & 240 & 92.5 \\
D2--D3 & 240 & 90.4 \\
\bottomrule\end{tabularx}
\par\smallskip
\begin{minipage}{\columnwidth}\footnotesize D1--D3 index the three decision raters; pairs are descriptive and share raters/items.
\end{minipage}
\endgroup

\end{table}
\begin{table}[!htbp]
\caption{\textbf{State-rater pairwise correlations.} The three pairwise values complement the mean inter-rater correlations in the main state-reference table.}
\label{tab:state-rater-pairs}\centering
\begingroup\small
\setlength{\tabcolsep}{3pt}
\begin{tabularx}{\columnwidth}{@{}l*{4}{>{\raggedleft\arraybackslash}X}@{}}
\toprule
\rowcolor{blue!7}\textbf{Pair} & \textbf{Trust} & \textbf{Respect} & \textbf{Dependence} & \textbf{Conflict} \\
\midrule
\textbf{S1--S2} & 0.76 & 0.66 & 0.61 & 0.82 \\
\rowcolor{gray!5}
\textbf{S1--S3} & 0.68 & 0.61 & 0.49 & 0.76 \\
\textbf{S2--S3} & 0.89 & 0.86 & 0.88 & 0.89 \\
\bottomrule\end{tabularx}
\par\raggedright\footnotesize Three independent state annotators, 120 checkpoints. S/D indices are task-specific, not disjoint participant pools.\par
\endgroup

\end{table}

Rater IDs are indexed separately for the two annotation tasks; those indices do not imply distinct, non-overlapping participant pools. File-integrity checks and retained collection records are separate from the substantive agreement analysis. The human reference evaluates the same constructed stories and is not ground truth about real people, nor a pairwise human preference between model-generated answers. The task-level breakdown in the main text is descriptive, because question identity and risk category are coupled in B01/B06.

\section{Extended Results and Sensitivity Analyses}
\label{app:extended}
\label{app:additional}
\paragraph{Sensitivity protocol.}
The further studies use a fixed 12-dyad subset, with two dyads per relationship type, on Qwen and DeepSeek. The schema sensitivity study (E5) evaluates trust/conflict alone, each of four leave-one-coordinate-out variants, and a rolling free-text relationship state of at most 80 words (FREE). Every variant has its own same-format reconstruction comparator. Numeric variants estimate event effects from the current state and event text; the four-field baseline (S4) reuses the primary hybrid states. Cross-schema differences therefore concern the implemented representation and construction choices, \textbf{not a dimension-only intervention}. The four decision probes are B01, B03, B06, and B09 at four checkpoints, giving 192 matched cells per model and variant before invalid outputs.

The update study changes the bounded rule to clipped linear addition, shifts all initial coordinates from 50 to 30 or 70, and reverses events within narrative stages. State trajectories quantify boundary behavior and final-state sensitivity; the linear arm additionally evaluates decisions against reconstruction on the same 12-dyad, four-probe subset. Initialization and reversal are state-level checks, not extra downstream decision runs. The history study compares controlled signal sequences with added fillers.

\subsection{Primary contrasts and individual variation}
Table~\ref{tab:primary-extended} provides standardized effects and sign counts alongside the paired contrasts. It also reports bootstrap intervals and decision-change rates. The unit for uncertainty is the dyad: checkpoint--question differences are paired first and averaged within dyad, followed by a mean across the 30 dyads. The primary bootstrap resamples dyads 10,000 times with seed 42. The standardized effect is $d_z=\bar\Delta/\operatorname{SD}(\Delta_d)$; $\Delta_d<0$ counts dyads with a negative paired willingness mean. Flip denotes categorical disagreement between the two conditions in that row. Models are not pooled, and comparison-specific flip rates are not errors relative to a ground truth condition.

\begin{table*}[!tp]
\caption{\textbf{Complete primary and secondary contrasts.} All three contrasts and model families, with dyad-level inference.}
\label{tab:primary-extended}\centering
\begingroup\small
\setlength{\tabcolsep}{3pt}
\renewcommand{\arraystretch}{1.06}
\begin{tabularx}{\textwidth}{@{}llXrcrr@{}}
\toprule
\rowcolor{blue!7}
\textbf{Model} & \textbf{Contrast} & \textbf{Mean [95\% $t$ CI]} & \textbf{$d_z$} & \textbf{Bootstrap CI} & \textbf{Flip (\%)} & \textbf{$\Delta_d<0$} \\
\midrule
Qwen & C1 & $-12.26\;[-15.25,-9.27]$ & -1.53 & $[-14.90,-9.28]$ & 39.7 & 28/30 \\
Qwen & C2 & $-7.79\;[-10.68,-4.89]$ & -1.00 & $[-10.41,-4.88]$ & 39.2 & 25/30 \\
Qwen & C3 & $-5.72\;[-7.10,-4.34]$ & -1.55 & $[-7.00,-4.41]$ & 19.7 & 29/30 \\
DeepSeek & C1 & $-8.07\;[-10.39,-5.74]$ & -1.30 & $[-10.18,-5.85]$ & 32.4 & 29/30 \\
DeepSeek & C2 & $-0.77\;[-3.02,+1.48]$ & -0.13 & $[-2.84,1.35]$ & 29.8 & 16/30 \\
DeepSeek & C3 & $+0.18\;[-1.18,+1.53]$ & 0.05 & $[-1.11,1.46]$ & 17.7 & 13/30 \\
Kimi & C1 & $-6.98\;[-9.27,-4.69]$ & -1.14 & $[-9.09,-4.81]$ & 34.3 & 26/30 \\
Kimi & C2 & $-0.81\;[-3.19,+1.58]$ & -0.13 & $[-3.02,1.46]$ & 31.0 & 18/30 \\
Kimi & C3 & $+0.34\;[-0.69,+1.36]$ & 0.12 & $[-0.61,1.32]$ & 17.7 & 13/30 \\
\bottomrule\end{tabularx}
\par\smallskip
\begin{minipage}{\textwidth}\footnotesize C1: online minus reconstruction; C2: online minus summary; C3: RSM + evidence minus retrieval. Flip is categorical disagreement for the stated contrast, not always reconstruction. $\Delta_d<0$ counts negative dyad mean differences. $d_z$ is the mean divided by the standard deviation of the 30 dyad differences. Bootstrap intervals resample dyads (10,000 draws, seed 42).
\end{minipage}
\endgroup

\end{table*}

\begin{figure*}[!tp]
\centering\includegraphics[width=\textwidth]{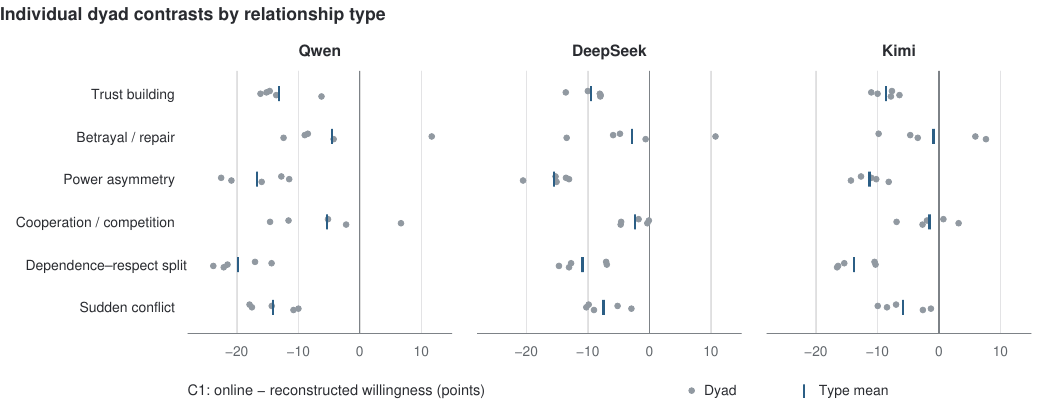}
\caption{\textbf{Individual dyad contrasts by relationship type.} Gray circles show all five dyads per type and model; blue ticks show type means. Axes include all positive and negative values.}
\Description{Three model columns and six relationship-type rows. Each row contains five individual online-minus-reconstructed willingness differences and their mean, plotted on the same horizontal scale.}
\label{fig:type-dyad-detail}
\end{figure*}

Figure~\ref{fig:type-dyad-detail} shows all 90 model--dyad C1 differences underlying the type means in the main figure. Positive individual contrasts are retained even where a type mean is negative. The figure characterizes the spread of the observed benchmark stories, not a formal between-type significance test. Table~\ref{tab:risk-extended} further reports all six memories by the three benchmark risk groups, retaining the 2/3/4 questions in low/medium/high risk. No repeated-cell standard error is presented as if every question were an independent dyad.

\begin{table*}[!tp]
\caption{\textbf{Willingness by risk group.} The complete condition-by-model breakdown; risk labels identify different questions.}
\label{tab:risk-extended}\centering
\begingroup\small
\setlength{\tabcolsep}{3pt}
\renewcommand{\arraystretch}{1.06}
\begin{tabularx}{\textwidth}{@{}Xrrrrrrrrr@{}}
\toprule
\rowcolor{blue!7}
 & \multicolumn{3}{c}{\textbf{Qwen}} & \multicolumn{3}{c}{\textbf{DeepSeek}} & \multicolumn{3}{c}{\textbf{Kimi}} \\
\cmidrule(lr){2-4}\cmidrule(lr){5-7}\cmidrule(l){8-10}
\textbf{Memory} & Low & Med. & High & Low & Med. & High & Low & Med. & High \\
\midrule
Full history & 76.3 & 65.7 & 39.4 & 73.3 & 62.6 & 42.2 & 74.0 & 63.0 & 44.0 \\
Query retrieval & 71.2 & 63.1 & 39.9 & 68.8 & 58.5 & 39.6 & 69.4 & 58.5 & 39.5 \\
Relational summary & 69.7 & 58.3 & 41.1 & 72.7 & 60.2 & 38.7 & 74.6 & 60.5 & 40.9 \\
Reconstruction & 69.2 & 60.3 & 49.9 & 71.5 & 63.5 & 53.2 & 72.6 & 62.8 & 54.0 \\
Online RSM & 60.9 & 49.4 & 34.6 & 63.0 & 55.8 & 45.1 & 65.3 & 56.1 & 47.0 \\
RSM + evidence & 67.4 & 55.9 & 34.3 & 65.7 & 56.9 & 42.7 & 68.1 & 57.7 & 41.5 \\
\bottomrule\end{tabularx}
\par\smallskip
\begin{minipage}{\textwidth}\footnotesize Descriptive willingness means, not accuracy. Each cell averages 30 dyad means; low/medium/high contain 2/3/4 probes per checkpoint (240/360/480 decision cells per condition).
\end{minipage}
\endgroup

\end{table*}

\subsection{Schema and linear-update intervals}
\label{app:schema-details}
\begin{table*}[!tp]
\caption{\textbf{Complete schema and linear-update contrasts.} C1 means and 95\% $t$ intervals across 12 dyad means; pairs count valid matched checkpoint--probe cells.}
\label{tab:additional-intervals}\centering\begingroup\small
\setlength{\tabcolsep}{4pt}
\renewcommand{\arraystretch}{1.05}
\begin{tabularx}{\textwidth}{@{}Xrcrc@{}}
\toprule
\rowcolor{blue!7}
 & \multicolumn{2}{c}{\textbf{Qwen}} & \multicolumn{2}{c}{\textbf{DeepSeek}} \\
\cmidrule(lr){2-3}\cmidrule(l){4-5}
\textbf{Variant} & Pairs & Mean [95\% CI] & Pairs & Mean [95\% CI] \\
\midrule
\rowcolor{blue!5}\textbf{Four fields (S4)} & 192 & $-14.35\;[-18.44,-10.27]$ & 192 & $-7.98\;[-11.14,-4.83]$ \\
Trust + conflict & 192 & $-14.73\;[-20.58,-8.88]$ & 192 & $-10.02\;[-15.16,-4.88]$ \\
Without respect & 192 & $-12.42\;[-15.95,-8.88]$ & 192 & $-9.08\;[-13.80,-4.35]$ \\
Without dependence & 192 & $-16.08\;[-20.99,-11.18]$ & 192 & $-11.49\;[-15.91,-7.08]$ \\
Without trust & 192 & $-18.69\;[-23.17,-14.22]$ & 192 & $-8.53\;[-13.57,-3.48]$ \\
Without conflict & 192 & $-11.89\;[-16.65,-7.13]$ & 192 & $-11.22\;[-15.33,-7.11]$ \\
Rolling free text (FREE) & 189 & $-2.81\;[-8.29,+2.68]$ & 192 & $-3.01\;[-5.49,-0.52]$ \\
Clipped linear & 192 & $-8.54\;[-13.83,-3.25]$ & 192 & $-4.70\;[-10.05,+0.66]$ \\
\bottomrule\end{tabularx}
\endgroup

\end{table*}
Table~\ref{tab:additional-intervals} retains every numerical schema, FREE, and the clipped-linear arm. Each dyad contributes its mean over valid matched online/reconstructed cells. Qwen FREE has four invalid records: reconstruction at \texttt{power\_02}, step 20, B01; online state at \texttt{depsplit\_01}, step 20, B01; and both modes at \texttt{depsplit\_01}, step 30, B01. They remove three matched pairs, leaving 189 instead of 192, with all 12 dyads retained. These cells are not replaced using another condition's output.

The two-field and four leave-one-field-out variants have negative intervals in both model families. FREE has a smaller-magnitude contrast, with a Qwen interval spanning zero. The DeepSeek linear interval also spans zero despite its negative mean. These intervals support more specific conclusions than a blanket statement that all variants are equally robust. The paired linear-minus-bounded changes are $+\ExpandedQwenLinearChangeMean$ (95\% CI $[\ExpandedQwenLinearChangeLo,\ExpandedQwenLinearChangeHi]$) and $+\ExpandedDeepSeekLinearChangeMean$ ($[\ExpandedDeepSeekLinearChangeLo,\ExpandedDeepSeekLinearChangeHi]$). E5 variants and the primary hybrid baseline differ in construction prompts and available event-effect priors, so across-arm differences do not isolate dimension count alone.

\subsection{History stress: four designs, one matched primary pair}
\label{app:stress-details}
Table~\ref{tab:stress-extended} distinguishes the signal and filler counts for all four histories. S10 and L100 preserve the same ordered ten-event signal core at matched signal checkpoints; L100 interleaves 90 fillers. S30 is the original 30-signal-event history, and M60 adds 30 fillers to that history. These rows are not four stages of a controlled increase in length with identical evidence. All stress results use the fixed 12-dyad subset and Qwen/DeepSeek, not Kimi.

\begin{table*}[!tp]
\caption{\textbf{History composition and C1 contrasts.} The matched S10/L100 comparison is separated from the distinct S30/M60 signal design.}
\label{tab:stress-extended}\centering
\begingroup\small
\setlength{\tabcolsep}{3pt}
\renewcommand{\arraystretch}{1.06}
\begin{tabularx}{\textwidth}{@{}llXX@{}}
\toprule
\rowcolor{blue!7}
\textbf{History} & \textbf{Signal/filler} & \textbf{Qwen C1 [95\% CI]} & \textbf{DeepSeek C1 [95\% CI]} \\
\midrule
S10 & 10 / 0 & $-12.91\;[-21.20,-4.61]$ & $-7.60\;[-13.24,-1.95]$ \\
S30 & 30 / 0 & $-14.00\;[-17.60,-10.39]$ & $-8.28\;[-11.65,-4.91]$ \\
M60 & 30 / 30 & $-21.75\;[-26.45,-17.06]$ & $-12.99\;[-15.91,-10.07]$ \\
L100 & 10 / 90 & $-2.25\;[-9.18,+4.67]$ & $+5.47\;[-0.47,+11.40]$ \\
\bottomrule\end{tabularx}
\par\smallskip
\begin{minipage}{\textwidth}\footnotesize Each interval uses 12 dyad means. Only S10/L100 share the ten-event signal core and matched signal checkpoints. S30/M60 use a different signal/checkpoint configuration; rows do not form a length-only trend.
\end{minipage}
\endgroup

\end{table*}
\begin{table*}[!tp]
\caption{\textbf{All memory conditions in the history-stress study.} Willingness and risk separation are distinct descriptive quantities.}
\label{tab:stress-conditions}\centering
\begingroup\small
\setlength{\tabcolsep}{3pt}
\renewcommand{\arraystretch}{1.06}
\begin{tabularx}{\textwidth}{@{}Xrrrrrrrr@{}}
\toprule
\rowcolor{blue!7}
 & \multicolumn{4}{c}{\textbf{Qwen}} & \multicolumn{4}{c}{\textbf{DeepSeek}} \\
\cmidrule(lr){2-5}\cmidrule(l){6-9}
\textbf{Memory} & S10 & S30 & M60 & L100 & S10 & S30 & M60 & L100 \\
\midrule
Full history & 55.7/38.4 & 57.6/39.0 & 67.8/45.2 & 51.9/45.3 & 53.2/33.1 & 56.9/31.2 & 66.1/32.6 & 52.0/38.4 \\
Query retrieval & 54.1/34.4 & 56.5/29.5 & 68.3/30.7 & 56.8/41.1 & 52.9/30.5 & 53.4/28.4 & 65.2/26.5 & 54.2/34.4 \\
Relational summary & 54.8/32.5 & 54.6/28.1 & 69.5/34.9 & 54.7/40.4 & 50.7/37.1 & 53.9/33.8 & 62.4/37.0 & 49.9/40.4 \\
Reconstruction & 50.3/25.1 & 59.7/18.9 & 75.1/20.9 & 56.9/24.6 & 55.6/20.9 & 61.5/17.7 & 74.0/16.1 & 57.1/20.6 \\
Online RSM & 37.4/25.7 & 45.7/25.9 & 53.3/32.3 & 54.7/26.1 & 48.0/18.9 & 53.2/17.3 & 61.0/17.6 & 62.6/17.1 \\
RSM + evidence & 43.7/35.6 & 50.2/31.6 & 60.1/34.3 & 55.3/37.2 & 49.8/23.7 & 53.6/21.4 & 62.6/22.3 & 60.4/23.2 \\
\bottomrule\end{tabularx}
\par\smallskip
\begin{minipage}{\textwidth}\footnotesize Each entry is mean willingness / low-minus-high-risk willingness, in points, averaged over 12 dyads. Low/high groups contain 2/4 different probes; the gradient is not a causal risk effect or accuracy measure.
\end{minipage}
\endgroup

\end{table*}

The paired S10-to-L100 change in C1 is $+\StressQwenChange$ for Qwen and $+\StressDeepSeekChange$ for DeepSeek; the latter model's L100 mean is positive. Table~\ref{tab:stress-conditions} retains the complete six-condition results rather than only the online risk gradient. State stability is also model-dependent: mean S10/L100 state distance is 21.46 for online versus 24.88 for reconstructed Qwen states, but 24.80 versus 17.68 for DeepSeek. These means average four-dimensional Euclidean distances over 48 unique matched checkpoints (four per dyad) per representation and model, not the repeated state copies across nine behavioral-question rows. Each dyad contributes the same four checkpoints. Online state is not uniformly more stable under filler insertion.

\subsection{Update dynamics across constructors}
\label{app:update-details}
Table~\ref{tab:state-update-extended} distinguishes the rule, LLM, and hybrid constructors under linear addition, initial states of 30/70, and within-stage order reversal. Distances use the 11 dyads shared by the locked state baseline and each variant; the missing baseline dyad is \texttt{scenario\_a}. Boundary rates use all available variant state rows. In contrast, the decision-level bounded/linear comparison uses the merged baseline and all 12 dyads. This denominator difference is preserved rather than silently enlarging the state-distance sample.

\begin{table*}[!tp]
\caption{\textbf{State-level update sensitivity.} Complete constructor-by-perturbation results; lower distance is not defined as a better relationship representation.}
\label{tab:state-update-extended}\centering
\begingroup\small
\setlength{\tabcolsep}{3pt}
\renewcommand{\arraystretch}{1.06}
\begin{tabularx}{\textwidth}{@{}Xlrrrr@{}}
\toprule
\rowcolor{blue!7}
 & & \multicolumn{2}{c}{\textbf{Qwen}} & \multicolumn{2}{c}{\textbf{DeepSeek}} \\
\cmidrule(lr){3-4}\cmidrule(l){5-6}
\textbf{Constructor} & \textbf{Change} & Distance & Bound.\% & Distance & Bound.\% \\
\midrule
Rule & LIN & 24.60 & 11.4 & 24.60 & 11.4 \\
Rule & INIT30 & 16.30 & 0.0 & 16.30 & 0.0 \\
Rule & INIT70 & 16.30 & 0.0 & 16.30 & 0.0 \\
Rule & ORDREV & 2.08 & 0.0 & 2.08 & 0.0 \\
LLM & LIN & 30.25 & 28.3 & 34.95 & 23.1 \\
LLM & INIT30 & 10.06 & 0.0 & 7.95 & 0.0 \\
LLM & INIT70 & 8.63 & 0.0 & 7.01 & 0.0 \\
LLM & ORDREV & 7.42 & 0.0 & 7.29 & 0.0 \\
Hybrid & LIN & 28.70 & 21.1 & 32.56 & 22.8 \\
Hybrid & INIT30 & 10.24 & 0.0 & 9.51 & 0.0 \\
Hybrid & INIT70 & 10.43 & 0.0 & 8.83 & 0.0 \\
Hybrid & ORDREV & 7.56 & 0.0 & 7.88 & 0.0 \\
\bottomrule\end{tabularx}
\par\smallskip
\begin{minipage}{\textwidth}\footnotesize Distance: mean final four-dimensional Euclidean distance from BASE over 11 matched dyads. Bound.\%: any coordinate within 0.5 of an endpoint, over all 360 variant state rows; available BASE has 330 rows and zero boundary-near rows. LIN: clipped-linear addition; INIT30/70: all coordinates start at 30/70; ORDREV: within-stage reversal. BASE uses bounded updates, start 50, and canonical order. Initialization offsets have norm 40. Rule-only rows coincide across models by construction; they are not model replications.
\end{minipage}
\endgroup

\end{table*}

For the hybrid constructor, shifting every initial coordinate from 50 to 30 or 70 creates a four-dimensional Euclidean separation of 40 from the baseline. After 30 events, the corresponding mean final distances are \ExpandedQwenInitLowDistance\ and \ExpandedQwenInitHighDistance\ for Qwen, and \ExpandedDeepSeekInitLowDistance\ and \ExpandedDeepSeekInitHighDistance\ for DeepSeek. Repeated updates attenuate the initial separation without erasing it. Within-stage event reversal yields final distances of \ExpandedQwenOrderDistance\ and \ExpandedDeepSeekOrderDistance, respectively, smaller than the linear-versus-bounded distances of \ExpandedQwenLinearDistance\ and \ExpandedDeepSeekLinearDistance\ on the same matched histories. The representation is thus sensitive to both its prior and the order in which evidence arrives, as expected of the implemented state-conditioned transition. The baseline trajectory data include 11 dyads for the state-distance comparisons; variant saturation uses all 360 available state rows, and the decision comparison includes 12 dyads.

Rule-only rows coincide across the two model columns because the deterministic rule uses the same event annotations; they are not independent cross-model replications. The linear variants exhibit boundary accumulation; initialization variants retain nonzero final differences, and order reversal also changes the final state. These results characterize the implemented dynamics. They do not demonstrate universal superiority of hybrid construction, nor do state-level perturbations alone establish downstream decision effects for every configuration.

\subsection{Repeat-run stability}
\label{app:retest-details}
The full Qwen repeat changes 898 of 6,480 categorical outputs. Table~\ref{tab:retest-extended} shows that this variability is present across memory conditions. Nevertheless, the C1 mean changes from $\COneQwen$ to $\RetestCOne$, preserving its sign for every dyad. We retain both cell-level variability and aggregate stability rather than using temperature zero as a claim of deterministic reproduction.
\begin{table}[!htbp]
\caption{\textbf{Qwen repeat-run differences by condition.} Same configured experiment, not additional independent evidence.}
\label{tab:retest-extended}\centering
\begingroup\small
\setlength{\tabcolsep}{3pt}
\renewcommand{\arraystretch}{1.06}
\begin{tabularx}{\columnwidth}{@{}Xrr@{}}
\toprule
\rowcolor{blue!7}
\textbf{Memory} & \textbf{Flip (\%)} & \textbf{Mean $|\Delta w|$} \\
\midrule
Full history & 10.0 & 5.17 \\
Query retrieval & 15.4 & 8.05 \\
Relational summary & 15.6 & 7.28 \\
Reconstruction & 13.5 & 6.68 \\
Online RSM & 15.8 & 4.56 \\
RSM + evidence & 12.9 & 5.39 \\
\bottomrule\end{tabularx}
\par
\begin{minipage}{\columnwidth}\footnotesize Qwen run IDs r1/r2, 1,080 matched cells per condition. $|\Delta w|$ is the absolute willingness difference in points; the repeat is not pooled into the primary sample.
\end{minipage}
\endgroup

\end{table}

\section{Paired Reference Uncertainty}
\label{app:paired-validation}
Paired 95\% percentile intervals use 10,000 resamples of 30 dyads (seed 42), retaining each dyad's checkpoints and questions. Correlations (including tied ranks) and agreement ratios are recomputed per resample. Intervals are exploratory, pointwise, conditional on the fixed three-rater reference, and not multiplicity-adjusted. State comparisons use original records at 116 shared checkpoints.

\noindent\textbf{Complementary state measures.} Spearman correlation assesses checkpoint ordering; absolute deviation measures distance from the human median. Preserving ordering does not ensure close ratings, so both measures are reported.

\par\noindent\begin{minipage}{\columnwidth}
\captionsetup{hypcap=false}
\captionof{table}{\textbf{Paired state intervals.} Online minus reconstructed $\rho$ and MAD; negative MAD differences mean smaller deviation.}
\label{tab:paired-state-intervals}
\centering
\begingroup\small
\setlength{\tabcolsep}{2pt}
\begin{tabularx}{\columnwidth}{@{}l*{3}{>{\raggedleft\arraybackslash}X}@{}}
\toprule
\rowcolor{blue!7}\textbf{Field} & \textbf{Qwen} & \textbf{DeepSeek} & \textbf{Kimi} \\
\midrule
\rowcolor{blue!7}\multicolumn{4}{l}{\textbf{Rank correlation} ($\rho_{\rm online}-\rho_{\rm rec}$)} \\
Trust & $[-0.15,0.01]$ & $[-0.12,0.02]$ & $[-0.15,0.00]$ \\
\rowcolor{gray!5}
Respect & $[-0.22,0.03]$ & $[-0.21,0.02]$ & $[-0.23,-0.04]$ \\
Dependence & $[-0.14,0.07]$ & $[0.01,0.24]$ & $[-0.06,0.22]$ \\
\rowcolor{gray!5}
Conflict & $[-0.29,-0.05]$ & $[-0.37,-0.11]$ & $[-0.31,-0.09]$ \\
\rowcolor{blue!7}\multicolumn{4}{l}{\textbf{Absolute deviation} (${\rm MAD}_{\rm online}-{\rm MAD}_{\rm rec}$)} \\
Trust & $[-12.3,-7.6]$ & $[-9.1,-4.8]$ & $[-8.2,-4.7]$ \\
\rowcolor{gray!5}
Respect & $[-12.0,-9.3]$ & $[-11.1,-8.6]$ & $[-8.0,-5.6]$ \\
Dependence & $[-14.8,-9.6]$ & $[-15.1,-9.0]$ & $[-13.4,-7.8]$ \\
\rowcolor{gray!5}
Conflict & $[-5.0,1.5]$ & $[-3.6,1.3]$ & $[-1.9,3.2]$ \\
\bottomrule\end{tabularx}
\endgroup

\end{minipage}\par

\par\noindent\begin{minipage}{\columnwidth}
\captionsetup{hypcap=false}
\captionof{table}{\textbf{Paired agreement intervals (pp).} Overall: 232 items; per probe: 116. Agreement levels: Tables~\ref{tab:main-results} and~\ref{tab:human-probes}.}
\label{tab:agreement-intervals}
\centering
\begingroup\small
\setlength{\tabcolsep}{2pt}
\begin{tabularx}{\columnwidth}{@{}l*{3}{>{\raggedleft\arraybackslash}X}@{}}
\toprule
\rowcolor{blue!7}\textbf{Contrast} & \textbf{Qwen} & \textbf{DeepSeek} & \textbf{Kimi} \\
\midrule
\rowcolor{blue!5}
O$-$R & $[-5.7,7.5]$ & $[0.4,13.3]$ & $[0.0,12.1]$ \\
\rowcolor{blue!5}
E$-$R & $[-2.6,6.0]$ & $[6.8,18.3]$ & $[7.2,18.8]$ \\
\rowcolor{gray!5}
O$-$Q & $[-10.8,2.2]$ & $[-10.1,3.0]$ & $[-10.2,3.3]$ \\
\rowcolor{gray!5}
E$-$Q & $[-8.1,1.7]$ & $[-2.6,6.7]$ & $[-0.4,7.3]$ \\
O$-$S & $[-5.8,6.5]$ & $[-12.3,-1.3]$ & $[-10.3,0.9]$ \\
E$-$S & $[-3.6,6.2]$ & $[-6.2,3.5]$ & $[-1.2,5.4]$ \\
\midrule
\rowcolor{blue!7}\multicolumn{4}{l}{\textbf{E$-$R by probe}} \\
B01 & $[-4.3,5.2]$ & $[-2.7,6.7]$ & $[-7.0,6.0]$ \\
B06 & $[-4.2,10.5]$ & $[13.8,32.8]$ & $[17.5,35.8]$ \\
\bottomrule\end{tabularx}
\endgroup

\end{minipage}\par
O: online RSM; E: RSM + evidence; R: reconstruction; Q: retrieval; S: summary. Positive differences mean closer human agreement, not objective correctness.

\section{Extended Related Work}
\label{app:related-work}

The Social Intelligence Modeling survey organizes research around social perception, understanding, generation, and simulation~\cite{song2026socialintelligence}. RSM concerns the representation carried between interpreting interaction evidence and selecting a later social action.

\paragraph{Agent memory and longitudinal personalization.}
Language-agent memory systems preserve experience in several forms. Generative Agents combine stored observations with reflection and retrieval~\cite{park2023generative}; Reflexion retains verbal feedback across trials~\cite{shinn2023reflexion}; MemoryBank and MemGPT organize persistent user information and context across interactions~\cite{zhong2024memorybank,packer2023memgpt}. Other work builds hierarchical summaries, associative retrieval, or evolving networks of linked memory notes~\cite{sarthi2024raptor,gutierrez2024hipporag,xu2025amem,ong2025theanine,wu2026gam,wang2026samem,yu2026agemem,sun2026pam,ma2026nemori,xu2026chainmemory,cao2026higmem,sun2026hmem,wang2023augmenting}. SAMem aligns experience retrieval with the agent's current state~\cite{wang2026samem}. These approaches establish that an agent's memory can be organized, revised, and retrieved rather than treated as an undifferentiated transcript. RSM studies a complementary memory design: maintaining an evolving, dyad-specific relationship interpretation alongside the episodes that support it, and examining how that representation affects later social decisions.

Longitudinal memory benchmarks and empirical studies examine conversational recall, temporal updates, personal-memory use, and the integration of remembered information into later tasks~\cite{maharana2024evaluating,wu2025longmemeval,du2024perltqa,tan2025membench,zhang2026memoryagentbench,uddin2026memora,bian2026realmem,shen2026mem2actbench,li2026locomoplus,xiong2026memory}. Personalization work likewise studies how profiles, preferences, and interaction histories shape future responses and actions~\cite{salemi2024lamp,zhao2025personalens,zhang2018personalizing,xu2022goldfish,jang2023chronicles,li2025hello,tan2025prospect}. PerLTQA, for example, includes social relationships among the kinds of information an assistant may remember~\cite{du2024perltqa}; dynamic persona extraction tracks changing user information~\cite{xu2022long}. RSM complements these capabilities. It represents a dyad-specific, evolving interpretation rather than only a fact about a user, a preference to retrieve, or a record to recall. Our evaluation therefore asks whether the maintained relationship state changes a decision about a candidate action, while retaining full-history, retrieval, and relational-summary conditions as meaningful comparators.

\paragraph{Relational modeling and social agents.}
Work in relationship science distinguishes dyadic perceptions and interdependence from attributes of an individual, and describes how trust, commitment, dependence, and relationship judgments change over time~\cite{fiske1992fourforms,kenny1984socialrelations,kelley1978interpersonal,emerson1976socialexchange,clark1979communal,rusbult1980commitment,rempel1985trust,mayer1995integrative,lewicki1998trust,dirks2001trust,luchies2013trust}. Computational trust and reputation systems similarly aggregate evidence about counterparties for later interaction~\cite{sabater2005trustreview,pinyol2013trustreview}. Relational-agent research has examined the formation and maintenance of human--computer relationships through repeated interaction~\cite{bickmore2005relationships}. At the agent-architecture level, CoALA describes modular memory, action spaces, and decision processes; RSM instantiates a persistent relationship state within that broader view~\cite{sumers2024coala}. Together, these strands motivate explicit relational representations in agents.

Language-agent research studies teamwork~\cite{li2023camel,hong2024metagpt} and role-playing~\cite{shao2023character,wang2024rolellm,xu2024magic}. Other work examines social reasoning and persona evaluation~\cite{zhou2024sotopia,chen2024socialbench,choi2023socket,sap2019social,sap2019atomic,forbes2020social,rashkin2019empathetic,kosinski2024evaluating,chen2024tombench,mou2025agentsense,mathur2025socialgenome,samuel2025personagym}. Social IQa and related benchmarks assess social commonsense and theory-of-mind judgments~\cite{sap2019social,choi2023socket,sap2019atomic,forbes2020social,kosinski2024evaluating}; SOTOPIA and other interactive environments evaluate agents pursuing social goals over dialogue~\cite{zhou2024sotopia,chen2024socialbench,chen2024tombench}. ReAdapt augments social-Web actions with an explicit state that includes relationships and is updated after observations; Agent Sociodrama updates directed, asymmetric relationships during multi-agent interaction~\cite{lin2026readapt,qi2026sociodrama}. RELATE-Sim models couples' relationship changes around consequential turning points through interactive narrative simulations~\cite{yue2025relatesim}. These works already represent or update social and relationship states. RSM studies a narrower memory-design comparison: whether carrying a directed dyad's state across a fixed event sequence changes later decisions relative to reconstructing the same four-field schema from the visible history at decision time. The four coordinates used here are an operational schema for these experiments, not a complete or universally validated psychology of relationships.

\paragraph{Social simulation and affective interpretation.}
Social-network simulation addresses a related problem at different levels of analysis. GA-S$^3$ uses group agents to represent collections of individuals with similar behavior in online events~\cite{zhang2025gas3}. MF-MDP couples evolving per-agent opinion states with collective dynamics for long-horizon simulation~\cite{zhang2026macromicro}. IntervenSim models the co-evolution of source-side interventions and crowd reactions in a feedback loop~\cite{zhang2026intervensim}. These systems make group structure, internal states, or interaction feedback explicit. RSM studies a complementary unit: a directed dyad's relationship interpretation, evaluated through maintenance versus same-schema reconstruction on fixed event histories. Our open-loop design does not test collective opinion prediction or intervention outcomes.

Affective interpretation is another adjacent capability. CUE-Bench evaluates how explicit expression, implicit affect, and pragmatic intent interact in Chinese discourse~\cite{zheng2026surfacing}. Such interpretation may inform an event-conditioned relationship update, but discourse-level affective stance and persistent dyadic state are different targets; our experiments do not evaluate CUE-Bench or demonstrate that RSM resolves implicit affect.

\paragraph{Semantic reasoning and state-space representations.}
The reasoning used to interpret an event is distinct from the memory that persists after that interpretation. LogicAgent combines semiotic-square-based semantic analysis, automated deduction, and reflective verification~\cite{zhang2026logicagent}. Logical Phase Transitions studies failures as logical depth increases and introduces neuro-symbolic curriculum tuning~\cite{zhang2026logicalphase}. These works examine reasoning structure and complexity; our maintenance-versus-reconstruction comparison instead concerns the state presented to a fixed downstream decision interface. Our experiments do not isolate logical depth or test either reasoning framework as a constructor.

State-space architectures provide another useful distinction. Coupled Mamba couples hidden-state chains across modalities for multimodal fusion~\cite{li2024coupledmamba}; HyperSSM combines hypergraph computation with state-space transitions for correlated-object motion reasoning~\cite{song2026hypergraphstate}. Their states encode task-specific latent dynamics. RSM exposes four interpretable relationship coordinates to the decision model, rather than using the state as an internal neural feature. Shared use of state transitions does not make these architectures relational-memory baselines, but it clarifies that a transition mechanism and the meaning assigned to its state are separate design choices.

\paragraph{Agentic Web and the decision interface.}
Web-agent benchmarks have progressed from website task execution to long-horizon interaction across textual, visual, and workplace interfaces~\cite{yao2022webshop,deng2023mind2web,zhou2024webarena,koh2024visualwebarena,drouin2024workarena,liu2024agentbench}. Personalized Web agents add user histories, browsing traces, or preference-conditioned actions to this setting~\cite{cai2025personalwab,kim2026persona2web}; surveys of agentic Web systems describe the broader shift toward agents acting across services and tasks~\cite{yang2025agenticweb,wang2024survey}. These systems motivate the Web context for RSM: an assistant that resumes work across sessions may need to remember not only a user's preferences, but also how its relationship with a recurring collaborator or service has changed.

RSM exposes a directed relationship state alongside decision context and selected episodes. This complements user models, Web navigation, social reasoning, and episodic memory. Our constructed, open-loop benchmark does not establish deployed Web performance or generalization to natural relationships.

\clearpage
\onecolumn
\section{Trajectory Coverage and Complete Atlas}
\label{app:trajectories}
Figure~\ref{fig:trajectory-overview} shows five-dyad means for each coordinate $j$, model $m$, and relationship type $g$:
\begin{equation}
 \bar s_{m,g,t}^{(j)}=\frac{1}{5}\sum_{d\in\mathcal{D}_g}s_{m,d,t}^{(j)}.
 \label{eq:appendix-trajectory-mean}
\end{equation}
Means use numerical steps 1--30 without smoothing, an added step zero, or turning-point alignment. Smooth means need not imply smooth individual trajectories.

The six atlas plates below show all 30 constructed dyads across three models (90 panels), with four coordinates per panel and types ordered as in Table~\ref{tab:benchmark-coverage}. Reconstructed states and coordinate-wise medians from three independent human annotators appear only at observed checkpoints, without aligning differing schedules or interpolating trajectories. Main-text cases are illustrative rather than representative.

\begin{center}
\captionsetup{hypcap=false}
\centering\includegraphics[width=\textwidth]{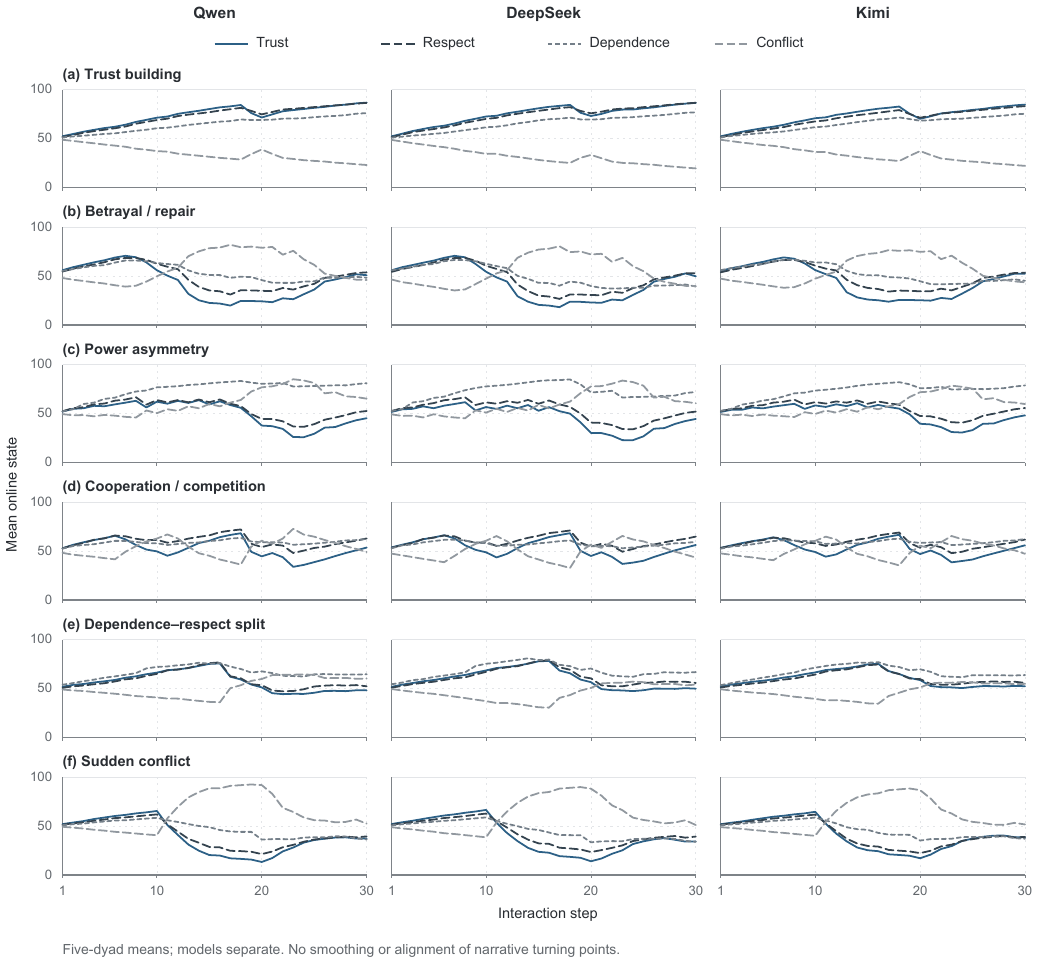}
\captionof{figure}{\textbf{Online state trajectories across the complete benchmark.} Six relationship types and three separate models. Each line is a five-dyad coordinate mean at the same numerical interaction step, not an individual trajectory or a confidence interval. The following pages show every individual dyad trajectory.}
\Description{Six rows of relationship types and three model columns. Each of the 18 panels plots four online state coordinates on the same zero-to-one-hundred scale over steps one to thirty. Solid blue and broken gray lines identify the four dimensions. No human or reconstructed checkpoint values are interpolated.}
\label{fig:trajectory-overview}
\end{center}

\clearpage
\foreach \plate in {1,...,6}{%
  \begin{figure}[p]
  \centering
  \includegraphics[page=\plate,width=\textwidth,height=0.94\textheight,keepaspectratio]{appendix/figureA_all_state_trajectories.pdf}
  \Description{Complete individual state trajectories, atlas plate \plate{} of six: five dyads by three models, with four coordinates per panel and observed human and reconstructed checkpoints.}
  \end{figure}
  \clearpage
}

\end{document}